\documentclass[letterpaper]{article} 
\usepackage[preprint]{aaai2027}  
\usepackage[hyphens]{url}  
\usepackage{graphicx} 
\usepackage{natbib}  
\usepackage{caption} 
\usepackage{algorithm}
\usepackage{algorithmic}
\usepackage{booktabs}
\usepackage{multirow}
\usepackage{amsmath}
\usepackage{placeins}
\usepackage[most]{tcolorbox}

\definecolor{betterblue}{RGB}{0,92,175}
\definecolor{worsered}{RGB}{180,35,35}
\newcommand{\better}[1]{\textcolor{betterblue}{(#1)}}
\newcommand{\worse}[1]{\textcolor{worsered}{(#1)}}
\newcommand{\best}[1]{\textbf{#1}}
\newcommand{\second}[1]{\underline{#1}}

\newtcolorbox{mycodebox}{
    colback=gray!10,
    colframe=gray!60,
    arc=4mm,
    boxrule=0.8pt,
    left=10pt, right=10pt,
    top=8pt, bottom=8pt,
    enhanced
}

\newtcolorbox{widecodebox}{
    colback=gray!10,
    colframe=gray!60,
    arc=4mm,
    boxrule=0.8pt,
    left=8pt, right=8pt,
    top=2pt, bottom=2pt,
    enhanced
}

\newtcblisting{fulltracebox}{
    colback=gray!10,
    colframe=gray!60,
    arc=2mm,
    boxrule=0.8pt,
    left=5pt, right=5pt,
    top=5pt, bottom=5pt,
    enhanced,
    breakable,
    listing only,
    listing options={
        basicstyle=\ttfamily\scriptsize,
        breaklines=true,
        breakatwhitespace=false,
        columns=fullflexible,
        keepspaces=true,
        showstringspaces=false,
        literate=
            {’}{{'}}1
            {²}{{\textsuperscript{2}}}1
            {·}{{\ensuremath{\cdot}}}1
            {×}{{\ensuremath{\times}}}1
            {ħ}{{\ensuremath{\hbar}}}1
            {Δ}{{\ensuremath{\Delta}}}1
            {τ}{{\ensuremath{\tau}}}1
            {→}{{\ensuremath{\rightarrow}}}1
            {≈}{{\ensuremath{\approx}}}1
            {≥}{{\ensuremath{\geq}}}1
    }
}

\newtcblisting{widefulltracebox}{
    colback=gray!10,
    colframe=gray!60,
    arc=2mm,
    boxrule=0.8pt,
    left=4pt, right=4pt,
    top=2pt, bottom=2pt,
    enhanced,
    listing only,
    listing options={
        basicstyle=\ttfamily\scriptsize,
        breaklines=true,
        breakatwhitespace=false,
        columns=fullflexible,
        keepspaces=true,
        showstringspaces=false
    }
}

\newtheorem{definition}{Definition}

\title{Post-Answer Rumination, Not Long Reasoning: Same-Trace Steering for Large Reasoning Models}
\author{
    Yee Zhing Liew\textsuperscript{\rm 1,\rm 2}\corresponding,
    Anwar P.P. Abdul Majeed\textsuperscript{\rm 3,\rm 4},
    Andrew Huey Ping Tan\textsuperscript{\rm 1}
}
\affiliations{
    \textsuperscript{\rm 1}School of Intelligent Manufacturing Ecosystem, Xi'an Jiaotong-Liverpool University, People's Republic of China\\
    \textsuperscript{\rm 2}Department of Computer Science, University of Liverpool, United Kingdom\\
    \textsuperscript{\rm 3}Department of Data Science and Artificial Intelligence, Faculty of Engineering and Technology (FET), Sunway University, Malaysia\\
    \textsuperscript{\rm 4}School of Robotics, Xi'an Jiaotong-Liverpool University, People's Republic of China\\
    yeezhing.liew23@student.xjtlu.edu.cn
}

\begin{document}

\maketitle

\begin{abstract}
Long reasoning helps large reasoning models solve difficult problems, but models often continue verifying after their answers stabilize. Existing efficiency methods may compress productive reasoning alongside this redundant continuation. We introduce RIFT, a training-free activation-steering method that targets post-answer rumination. RIFT learns an aggregated steering direction from same-trace contrasts between rumination and natural finalization, reducing between-trace variation in task and answer content. Across models and reasoning domains, RIFT shortens generations while preserving or improving accuracy in most settings. Phase-level analysis indicates that its savings concentrate after answer stabilization while largely preserving productive reasoning. These results support answer-conditioned finalization as a more selective objective than generic reasoning compression.
\end{abstract}

\begin{links}
    \link{Code}{https://github.com/potato0o/post-answer-rumination-rift}
\end{links}

\section{Introduction}

Large language models increasingly solve difficult mathematical, coding, and scientific problems by producing extended reasoning traces. Chain-of-thought prompting and test-time computation show that intermediate reasoning and additional inference-time computation can improve performance on multi-step tasks \cite{wei2022chain,snell2024scaling}. Recent large reasoning models, such as OpenAI o-series models and DeepSeek-R1, make this tradeoff explicit: reinforcement learning on verifiable tasks encourages models to search, verify, and revise over long horizons before emitting a final answer \cite{openai2026openaio1card, guo2025deepseek}. However, the same deliberative behavior can persist after the answer has already stabilized. A model may derive the correct answer, state it, and then continue checking, rephrasing, or recomputing without changing the final result.

This has motivated a growing line of early-stopping methods for reasoning models. Existing approaches monitor answer convergence, entropy, reflective redundancy, or intermediate stopping signals to terminate chain-of-thought generation and reduce inference-time cost \cite{liu2025answer,mao2025early,sun2026stop,yan2026entrocut}. These methods demonstrate that reasoning traces often contain substantial computational slack. However, the target should not be long reasoning itself. Difficult questions may require extended productive computation, and globally compressing reasoning traces risks removing useful intermediate work \cite{caldarella2026thinkingpastanswerevaluating}. We instead target \emph{post-answer rumination}: redundant continuation after the answer has stabilized and later reflection no longer changes correctness. In this regime, the model does not need to reason less in general; it needs to finalize once the answer is already settled.

\begin{figure*}[t]
\centering
\includegraphics[width=\textwidth]{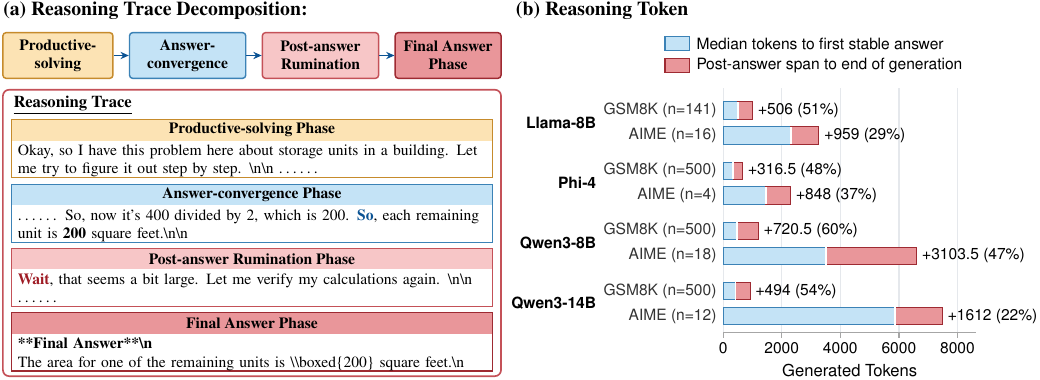}
\caption{(a) A successful reasoning trace can be decomposed into productive solving, answer convergence, post-answer rumination, and final-answer emission. (b) On GSM8K and AIME traces, the post-answer span from the first stable answer to the end of reasoning can account for a substantial share of generated tokens; harder AIME problems require more computation for productive solving than GSM8K but still exhibit post-answer continuation.}
\label{fig:intuition}
\end{figure*}

Figure~\ref{fig:intuition}(a) shows that a successful trace can continue verifying an answer that is already stable instead of moving directly from solving to final-answer emission.  Figure~\ref{fig:intuition}(b) quantifies this decomposition on GSM8K and AIME. Because AIME is generally more difficult, it requires more computation before the first stable answer is reached. Nevertheless, both benchmarks still devote a substantial number of tokens to post-answer continuation. This shows that high reasoning cost is not always wasteful, but continuation after answer stabilization is what we should target.

We propose \textbf{RIFT} (\emph{Rumination-Informed Finalization Transition Steering}), a training-free latent steering method for mitigating post-answer rumination in large reasoning models. RIFT estimates a finalization direction from two windows within the same generated trace: a post-answer rumination window after the first stable correct answer and an exit window near the model’s natural transition to final-answer emission. Drawing both windows from the same trace helps limit between-example variation in the question, answer, and domain before aggregation. The resulting direction targets the transition from redundant continuation to natural finalization, rather than a generic preference for shorter reasoning. This paper makes the following contributions:

\begin{itemize}
    \item We formalize \emph{post-answer rumination} as an answer-conditioned phase of LRM generation, separating redundant continuation after a stable correct answer from productive reasoning length.

    \item We introduce a same-trace steering estimator for natural finalization. Its primary state contrast compares post-answer rumination and exit states within one generated trace, reducing between-trace variation in task and answer content. An auxiliary finite-difference displacement contrast refines this estimator by comparing local endpoint change within the two windows.

\end{itemize}

\section{Related Work}

\subsection{Reasoning Length and Overthinking}

Chain-of-thought prompting established that eliciting intermediate reasoning can improve model performance on arithmetic, commonsense, and symbolic reasoning tasks \cite{wei2022chain}. Verification and process-supervision studies further suggest that reasoning traces contain useful intermediate structure rather than merely post-hoc explanations \cite{lightman2023verify}. More recent work on test-time computation studies how additional samples, search, or deliberation should be allocated across problems of varying difficulty \cite{snell2024scaling}. These results motivate extended reasoning when additional computation contributes to solving the problem.

However, longer reasoning is not uniformly beneficial. Recent analyses report overthinking, redundant validation loops, and unnecessary reflective content that increase inference cost and can degrade answer reliability \cite{sui2025stop,chen2025not}. This creates a tension that reasoning length is valuable when it supports problem solving, but wasteful when it continues after the answer has already stabilized. The problem is therefore not simply to shorten reasoning globally, but to distinguish productive deliberation from redundant post-answer continuation.

\subsection{Prompt- and Decoder-Level Stopping}

Existing reasoning-efficiency methods differ not only in the stopping signal they use, but also in the interface through which stopping is induced. Prompt- and decoder-level methods elicit intermediate answers during generation. ES-CoT asks the model to produce a step answer at the end of each reasoning step, tracks the run length of consecutive identical step answers, and terminates generation once this run length indicates answer convergence \cite{mao2025early}. Similarly, answer-convergence methods exploit the observation that models often reach a stable final answer before the end of the full reasoning trace, using strategies such as answer-consistency stopping, end-of-reasoning token adjustment, or learned stopping predictors \cite{liu2025answer}. These approaches are attractive because they require limited model access. However, they mediate stopping decisions through auxiliary textual probes, external consistency checks, learned predictors, or decoder-side control rules. These dependencies can add generation overhead and make stopping reliability sensitive to answer extraction, intermediate-output formatting, and normalization. Latent steering provides a complementary intervention interface by acting directly on the model’s internal representations during generation, reducing reliance on auxiliary text-based stopping pipelines.

\subsection{Latent Steering for Reasoning Efficiency}

Representation steering offers a way to bias the model toward a target generation behavior while preserving the prompt. Activation and representation steering provide training-free mechanisms for modifying model behavior through hidden-state interventions. Activation engineering and Contrastive Activation Addition construct behavioral directions from activation differences \cite{turner2023steering,rimsky2024steering}, while representation engineering studies population-level latent representations as targets for monitoring and control \cite{zou2023representation}. Related vector-based methods, including in-context vectors and function vectors, further suggest that task- or behavior-relevant information can often be represented by compact directions in activation space \cite{liu2023icv,todd2023function,zhuang2026reliablecontrolpointselectionsteering}.

Recent work applies this idea to reasoning efficiency. Manifold Steering identifies an overthinking-related activation direction and projects it onto a low-dimensional activation manifold to reduce noisy intervention effects \cite{huang2026mitigating}. Efficiency Steering exploits the contrast between efficient and verbose correct reasoning trajectories to derive a representation-space direction that encourages more concise reasoning \cite{zhao2025exploring}. SEAL decomposes reasoning traces into execution, reflection, and transition thoughts, then applies a training-free latent intervention to calibrate reasoning behavior \cite{chen2025seal}. These methods show that latent steering can reduce redundant reasoning without retraining the underlying model.

The remaining gap concerns the specificity of the target behavior. Existing latent-steering methods often target broad attributes associated with shorter reasoning, using contrasts such as short versus long traces, efficient versus verbose traces, or execution versus reflection phases. They typically estimate these directions through population-level contrasts across different examples, so nuisance variation in problem type, task difficulty, answer format, domain, and solution can also enter the estimate. The resulting direction may encode a general preference for shorter reasoning rather than the transition from redundant continuation to finalization.

\section{Problem Formulation}

Let \(M_\theta\) denote a fixed large reasoning model. Given an input question \(x_i\) with ground-truth answer \(a_i\), a fixed decoding policy generates a reasoning trace
\[
y_i = (y_{i,1}, \ldots, y_{i,T_i})
\]
followed by a final answer \(\hat{a}_i\). We distinguish answer correctness from reasoning cost. A generation can be correct while still expending substantial computation after the answer has already stabilized.

We study post-answer rumination on successful vanilla traces for which \(\hat{a}_i = a_i\). As illustrated in Figure~\ref{fig:intuition}, such traces can be decomposed into three observable phases. In the productive-solving phase, the model derives, searches, computes, or revises in ways that may affect the final answer. In the answer-convergence phase, the trace first contains a conclusion-like answer span whose normalized answer agrees with both \(\hat{a}_i\) and \(a_i\). After this point, the model may enter a post-answer rumination phase, in which it continues generating reasoning despite having already reached the correct answer.

\begin{definition}[Stable answer point]
For a successful trace \(i\), let \(t_i^{\mathrm{stable}}\) denote the token index at the end of the earliest conclusion-like answer span satisfying three conditions: (i) its normalized answer matches the final answer \(\hat{a}_i\); (ii) its normalized answer matches the ground-truth answer \(a_i\); and (iii) all later explicit answer mentions remain consistent with this answer. We refer to \(t_i^{\mathrm{stable}}\) as the stable answer point.
\end{definition}

\begin{definition}[Post-answer rumination]
For a successful trace \(i\), post-answer rumination is the answer-conditioned segment of generation after \(t_i^{\mathrm{stable}}\) in which the model continues to verify, restate, re-derive, or justify the already-stabilized answer without changing it. Operationally, a span is treated as post-answer rumination only when the trace satisfies four conditions: (i) the final answer is correct; (ii) the first conclusion-like answer span matches both the final answer and the ground truth; (iii) the subsequent continuation contains reflective, redundant, or self-checking content; and (iv) all later explicit answer mentions remain consistent. This definition excludes late correction, where additional reasoning changes an initially wrong or unstable answer into the correct final answer.
\end{definition}

Let \(t_i^{\mathrm{end}}\) denote the token index at the model's natural transition from reasoning to final-answer emission, such as the end of the thinking block. Measuring token indices from the start of generated reasoning, we define
\[
T_i^{\mathrm{pre}} = t_i^{\mathrm{stable}},
\qquad
T_i^{\mathrm{post}} = t_i^{\mathrm{end}} - t_i^{\mathrm{stable}} .
\]
Here, \(T_i^{\mathrm{pre}}\) measures the amount of computation required for vanilla generation to reach a stable correct answer, whereas \(T_i^{\mathrm{post}}\) measures the post-stabilization continuation targeted by RIFT. A trace is therefore not considered wasteful merely because it is long; it is wasteful when a substantial fraction of its length lies after answer stabilization and no longer contributes to correctness.

The goal is to estimate a layer-wise latent steering direction \(v^{(l)}\) that reduces post-stabilization continuation while preserving the productive reasoning required before answer convergence. Under steering, the generated trace itself changes. Let \(\tilde{y}_i^{v,\lambda}\) and \(\tilde{a}_i^{v,\lambda}\) denote the trace and final answer produced when direction \(v\) is applied with strength \(\lambda\). If \(\tilde{a}_i^{v,\lambda}=a_i\) and the steered trace contains an identifiable stable answer point, we define
\[
\widetilde{T}_i^{\mathrm{post}}(v,\lambda)
=
\tilde{t}_i^{\mathrm{end}}(v,\lambda)
-
\tilde{t}_i^{\mathrm{stable}}(v,\lambda).
\]
If no stable correct answer point exists, this quantity is not assigned a value of zero; the generation is instead captured by accuracy, parse-failure, and premature-finalization diagnostics. Let \(C_i(v,\lambda)=1\) indicate that the steered generation is correct and has an identifiable stable answer point. Ideally, a steering method should reduce post-answer continuation on this valid diagnostic subset while controlling failures separately:
\[
\begin{array}{ll}
\min_{v,\lambda} &
\mathrm{E}\!\left[
\widetilde{T}_i^{\mathrm{post}}(v,\lambda)
\mid C_i(v,\lambda)=1
\right] \\
\mathrm{s.t.} & \Delta \mathrm{Acc}(v,\lambda) \leq \epsilon, \\
& P_{\mathrm{prem}}(v,\lambda) \leq \rho .
\end{array}
\]
Here, \(\lambda\) denotes the intervention strength, \(\Delta \mathrm{Acc}\) is the accuracy drop relative to vanilla generation, and \(P_{\mathrm{prem}}\) is the premature-finalization rate. A premature finalization occurs when steering induces an incorrect, incomplete, or invalid final answer that vanilla generation would not have produced.

Importantly, \(t_i^{\mathrm{stable}}\) is a retrospective diagnostic used for analysis and direction construction; it is not available as an inference-time oracle. RIFT therefore does not assume knowledge of when the model has become correct during deployment. Instead, it uses successful vanilla traces to estimate a latent direction associated with the transition from post-answer rumination to natural finalization, and applies this direction during generation to bias the model toward finalizing without explicitly observing \(t_i^{\mathrm{stable}}\).

\section{Method}
\label{sec:method}

\begin{figure}[t]
    \centering
    \includegraphics[width=\linewidth]{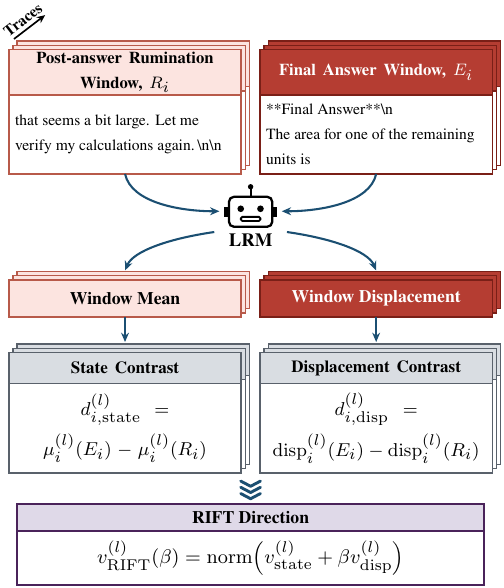}
    \caption{RIFT direction construction. Trace excerpts are adapted from Figure~\ref{fig:intuition}(a).}
    \label{fig:method}
\end{figure}

RIFT is a three-phase procedure. Phase 1 constructs post-answer rumination traces and extracts the hidden states. Phase 2 converts these states into a layer-wise finalization direction. Once extracted, this direction is fixed and reused for all subsequent interventions. Phase 3 applies the steering direction during autoregressive decoding. RIFT is answer-conditioned in direction construction but uses an unconditional fixed-start intervention at inference time. Figure~\ref{fig:method} summarizes the offline direction-construction stage using the trace example from Figure~\ref{fig:intuition}(a).

\subsection{Phase 1: Trace Gating and Hidden-State Extraction}

For each training question, the target model samples a complete reasoning trace under a fixed decoding policy. RIFT freezes this rollout pool before any hidden-state extraction.

RIFT then applies a trace gate to identify cases of post-answer rumination. The parser uses regular-expression answer patterns and the task answer normalizer to find candidate answer spans inside the reasoning block. A trace enters the direction-construction set only if it satisfies six conditions: (i) the final answer must match the ground truth; (ii) the reasoning block must contain an earlier conclusion-like answer span, such as a boxed answer or an answer phrase, whose normalized value also matches the ground truth; (iii) this candidate must pass a confidence gate: the answer tokens have low entropy under teacher-forced replay, which rejects traces where the model mentions the right value while still being uncertain; (iv) a reflection marker such as checking, verification, or reconsideration must appear soon after the candidate answer; (v) the continuation after this point must be long enough to form a nontrivial rumination window; (vi) later explicit answer mentions must remain consistent with the accepted answer. These gates favor clean rumination examples over broad coverage.

For every accepted trace \(i\), let \(t_i^{\mathrm{stable}}\) be the end of the accepted stable answer span, \(r_i\) the first reflection marker after it, and \(t_i^{\mathrm{end}}\) the model's natural transition out of reasoning. RIFT then defines two windows:
\[
\begin{array}{l}
R_i = \{r_i + g_R, \ldots, r_i + g_R + w_R - 1\},\\
E_i = \{t_i^{\mathrm{end}} - g_E - w_E, \ldots, t_i^{\mathrm{end}} - g_E - 1\}.
\end{array}
\]
The rumination window \(R_i\) captures redundant continuation after the answer has stabilized. The exit window \(E_i\) captures the model's own finalization behavior shortly before it leaves the reasoning block. Guard gaps \(g_R\) and \(g_E\) keep both windows away from answer spans and structural delimiters, reducing the risk that the direction learns formatting artifacts rather than a finalization transition.

After gating, RIFT replays each accepted trace with teacher forcing to extract hidden states at the selected layers. Let \(P_i\) be the prompt length and \(h_{i,t}^{(l)}\) the hidden state at absolute token position \(t\) in layer \(l\). Replay gives hidden states for \(R_i\) and \(E_i\) without changing the sampled text.

\subsection{Phase 2: RIFT Direction Construction}

RIFT estimates a direction from post-answer rumination states toward natural finalization states. For a generated-token window \(W\), define the layer-wise mean state
\[
\mu_i^{(l)}(W)
=
\frac{1}{|W|}
\sum_{t \in W} h_{i,P_i+t}^{(l)} .
\]
The trace-level state contrast is
\[
d_{i,\mathrm{state}}^{(l)}
=
\mu_i^{(l)}(E_i) - \mu_i^{(l)}(R_i).
\]
By convention, positive steering runs from rumination-window states toward exit-window states from the same trace. Because both windows come from one solution trace, this contrast holds the question, answer, and domain identity fixed.

This paired construction is what separates RIFT from cross-example short-versus-long contrasts. If a direction is estimated by subtracting one set of questions from another, the direction can absorb task type, topic, answer format, or dataset difficulty. RIFT instead takes the difference within a single completed trace, reducing between-trace variation before aggregation. The two windows still differ in token position and local context, but their contrast is tied more directly to the transition from redundant reflection into finalization. This design supports cross-domain use: a direction extracted from GSM8K traces is evaluated as a finalization direction on harder math, scientific question answering, and code generation rather than rebuilt for each benchmark.

The state contrast captures the separation between the mean rumination and exit states. RIFT augments this estimator with a finite-difference displacement component that records how the hidden state changes within each window. For a contiguous ordered window \(W=(w_1,\ldots,w_m)\), with \(m\geq2\), define its mean displacement as
\[
\begin{aligned}
\mathrm{disp}_i^{(l)}(W)
&=
\frac{1}{m-1}
\sum_{j=1}^{m-1}
\bigl(
h_{i,P_i+w_{j+1}}^{(l)}
-
h_{i,P_i+w_j}^{(l)}
\bigr)\\
&=
\frac{h_{i,P_i+w_m}^{(l)}-h_{i,P_i+w_1}^{(l)}}{m-1}.
\end{aligned}
\]
The adjacent differences telescope, so this statistic equals the endpoint displacement averaged over the \(m-1\) token-to-token steps. It provides a compact measure of local hidden-state change across the window. The trace-level displacement contrast is
\[
d_{i,\mathrm{disp}}^{(l)}
=
\mathrm{disp}_i^{(l)}(E_i)
-
\mathrm{disp}_i^{(l)}(R_i).
\]
Subtracting the rumination displacement from the exit displacement isolates the local change associated with natural finalization. This term supplies information that the mean-state contrast omits: the state contrast identifies where the two windows lie in activation space, while the displacement contrast identifies how their hidden states change across nearby positions. RIFT therefore uses displacement as an auxiliary refinement to its primary rumination-to-exit state contrast.

Each valid trace-level direction is normalized before aggregation. With \(\mathrm{norm}(u)=u/\|u\|_2\), the layer-wise primary state vector and auxiliary displacement vector are
\[
\begin{array}{l}
v_{\mathrm{state}}^{(l)}
=
\mathrm{norm}\!\left(
\frac{1}{|\mathcal{I}_{\mathrm{state}}^{(l)}|}
\sum_{i \in \mathcal{I}_{\mathrm{state}}^{(l)}}
\mathrm{norm}(d_{i,\mathrm{state}}^{(l)})
\right),\\[4pt]
v_{\mathrm{disp}}^{(l)}
=
\mathrm{norm}\!\left(
\frac{1}{|\mathcal{I}_{\mathrm{disp}}^{(l)}|}
\sum_{i \in \mathcal{I}_{\mathrm{disp}}^{(l)}}
\mathrm{norm}(d_{i,\mathrm{disp}}^{(l)})
\right).
\end{array}
\]
Here, \(\mathcal{I}_{\mathrm{state}}^{(l)}\) and \(\mathcal{I}_{\mathrm{disp}}^{(l)}\) contain traces with valid, nonzero contrasts for the corresponding component. The final RIFT direction adds the auxiliary displacement vector to the primary state vector:
\[
v_{\mathrm{RIFT}}^{(l)}(\beta)
=
\mathrm{norm}\!\left(
v_{\mathrm{state}}^{(l)}
+ \beta v_{\mathrm{disp}}^{(l)}
\right).
\]
The auxiliary displacement weight \(\beta\) controls the relative contribution of the normalized displacement vector.

\subsection{Phase 3: Steering}

At inference time, RIFT registers an activation hook at a selected transformer layer and modifies the current final-position hidden state during autoregressive decoding:
\[
h_t^{(l)}
\leftarrow
h_t^{(l)} + \lambda \|h_t^{(l)}\|_2 \, v_{\mathrm{RIFT}}^{(l)}(\beta).
\]
Because \(\|v_{\mathrm{RIFT}}^{(l)}(\beta)\|_2 = 1\) and no post-hoc renormalization is applied, \(\lambda\) scales the perturbation as a fraction of the current hidden-state norm (e.g., \(\lambda = 0.2\) adds a vector with 20\% of \(\|h_t^{(l)}\|_2\)). Direction construction is one-time offline, and each active decoding step performs only a single \(O(d)\) norm-scaling and residual addition, so token reductions translate directly into fewer decoding steps and lower latency.

\section{Experiments}

\subsection{Experimental Setup}
For each model, we extract a single steering direction from GSM8K training rollouts and keep it fixed across all downstream benchmarks; the appendix details trace filtering, hidden-state extraction, and the shared steering protocol.

\paragraph{Baselines.}
The main comparison focuses on training-free latent steering. We compare against CAA \cite{rimsky2024steering}, Efficiency Steering \cite{zhao2025exploring}, SEAL \cite{chen2025seal}, and Manifold Steering \cite{huang2026mitigating} along with vanilla decoding as the no-intervention reference.

\paragraph{Models.}
The experiments use four open-weight LRMs: DeepSeek-R1-Distill-Llama-8B \cite{guo2025deepseek}, Phi-4-Mini-Reasoning \cite{xu2025phi4minireasoningexploringlimitssmall}, Qwen3-8B, and Qwen3-14B \cite{yang2025qwen3technicalreport}. Each model is evaluated with its provider chat template and deterministic greedy decoding.

\paragraph{Datasets and Metrics.}
Directions are built on the GSM8K training set \cite{cobbe2021trainingverifierssolvemath} and evaluated on GSM8K test, combined AIME 2024/2025 \cite{dekoninck2026benchmarksmatharenaevaluationplatform}, GPQA-Diamond \cite{rein2023gpqagraduatelevelgoogleproofqa}, and LiveCodeBench v6 \cite{jain2024livecodebenchholisticcontaminationfree}, testing both in-domain math and cross-domain science/code transfer. We report pass@1 accuracy (Avg@4 on LiveCodeBench) and median generated tokens.

\paragraph{Implementation Details.}
Experiments run on a 40GB NVIDIA A100 using PyTorch and Hugging Face Transformers. Direction construction uses 500 accepted GSM8K training traces per model (all 141 accepted traces for DS-Llama-8B under the Phase~1 filter). All steering methods start at generated token 50.

\subsection{Results}

\begin{table*}[!t]
\centering
\small
\setlength{\tabcolsep}{1pt}
\renewcommand{\arraystretch}{1.08}
\begin{tabular}{@{}clcccccccc@{}}
\toprule
Model & Method & \multicolumn{2}{c}{GSM8K Test} & \multicolumn{2}{c}{AIME 24/25} & \multicolumn{2}{c}{GPQA-Diamond} & \multicolumn{2}{c}{LiveCodeBench} \\
\cmidrule(lr){3-4}\cmidrule(lr){5-6}\cmidrule(lr){7-8}\cmidrule(lr){9-10}
& & Acc. \(\uparrow\) & Tokens \(\downarrow\) & Acc. \(\uparrow\) & Tokens \(\downarrow\) & Acc. \(\uparrow\) & Tokens \(\downarrow\) & Acc. \(\uparrow\) & Tokens \(\downarrow\) \\
\midrule
\multirow{6}{*}{Llama-8B} & Vanilla & 0.682 & 435 & 0.400 & 10634 & \second{0.399} & 5642 & 0.126 & 12856 \\
& \textbf{RIFT} & \second{0.715 \better{4.78}} & \second{430 \better{-1.15}} & \second{0.450 \better{12.50}} & \best{7351 \better{-30.87}} & \best{0.414 \better{3.80}} & \best{5475 \better{-2.96}} & \best{0.154 \better{22.73}} & \best{11397 \better{-11.35}} \\
& CAA & 0.686 \better{0.56} & 472 \worse{8.51} & 0.383 \worse{-4.17} & 10432 \better{-1.90} & 0.389 \worse{-2.53} & 5812 \worse{3.01} & 0.124 \worse{-1.14} & 13783 \worse{7.21} \\
& ES & 0.681 \worse{-0.22} & \best{426 \better{-2.07}} & \best{0.467 \better{16.67}} & 10324 \better{-2.92} & \second{0.399 (0.00)} & 5669 \worse{0.48} & 0.129 \better{2.27} & 12856 (0.00) \\
& SEAL & 0.686 \better{0.56} & 481 \worse{10.57} & 0.383 \worse{-4.17} & 10504 \better{-1.22} & 0.374 \worse{-6.33} & 5723 \worse{1.44} & 0.143 \better{13.64} & 12670 \better{-1.45} \\
& MS & \best{0.728 \better{6.67}} & 542 \worse{24.60} & \second{0.450 \better{12.50}} & \second{9457 \better{-11.07}} & \second{0.399 (0.00)} & \second{5623 \better{-0.34}} & \second{0.146 \better{15.91}} & \second{11984 \better{-6.78}} \\
\midrule
\multirow{6}{*}{Phi-4} & Vanilla & 0.931 & 868 & 0.167 & 32768 & 0.207 & 2226 & \second{0.091} & 1840 \\
& \textbf{RIFT} & \second{0.950 \better{2.04}} & \best{705 \better{-18.78}} & \best{0.200 \better{20.00}} & \best{2764 \better{-91.56}} & \best{0.242 \better{17.07}} & \best{1737 \better{-21.97}} & \best{0.137 \better{50.00}} & \best{1732 \better{-5.87}} \\
& CAA & 0.913 \worse{-1.95} & 808 \better{-6.91} & 0.167 (0.00) & 20240 \better{-38.23} & 0.217 \better{4.88} & 1823 \better{-18.10} & 0.053 \worse{-42.19} & 1801 \better{-2.12} \\
& ES & 0.937 \better{0.65} & 759 \better{-12.56} & \second{0.183 \better{10.00}} & 23758 \better{-27.50} & 0.141 \worse{-31.71} & 2234 \worse{0.36} & 0.069 \worse{-25.00} & 1835 \better{-0.27} \\
& SEAL & 0.948 \better{1.79} & 811 \better{-6.57} & 0.167 (0.00) & 30640 \better{-6.49} & 0.202 \worse{-2.44} & 1929 \better{-13.34} & 0.063 \worse{-31.25} & 1811 \better{-1.58} \\
& MS & \best{0.952 \better{2.28}} & \second{723 \better{-16.71}} & \best{0.200 \better{20.00}} & \second{19022 \better{-41.95}} & \second{0.232 \better{12.20}} & \second{1804 \better{-18.96}} & 0.087 \worse{-4.69} & \second{1742 \better{-5.33}} \\
\midrule
\multirow{6}{*}{Qwen3-8B} & Vanilla & 0.960 & 1664 & \second{0.717} & 14738 & \best{0.641} & 6108 & 0.309 & 13464 \\
& \textbf{RIFT} & \best{0.975 \better{1.58}} & 1264 \better{-24.04} & \best{0.733 \better{2.33}} & \second{11962 \better{-18.84}} & \second{0.606 \worse{-5.51}} & \second{4150 \better{-32.06}} & \best{0.316 \better{2.31}} & \best{11630 \better{-13.62}} \\
& CAA & 0.943 \worse{-1.74} & 1269 \better{-23.74} & 0.650 \worse{-9.30} & 13246 \better{-10.12} & 0.465 \worse{-27.56} & 5933 \better{-2.87} & 0.203 \worse{-34.26} & 13001 \better{-3.44} \\
& ES & 0.954 \worse{-0.63} & 1143 \better{-31.31} & 0.700 \worse{-2.33} & 12328 \better{-16.35} & 0.571 \worse{-11.02} & 5865 \better{-3.98} & 0.257 \worse{-16.67} & 13552 \worse{0.65} \\
& SEAL & 0.943 \worse{-1.74} & \best{841 \better{-49.46}} & 0.417 \worse{-41.86} & \best{7037 \better{-52.25}} & 0.444 \worse{-30.71} & \best{3146 \better{-48.49}} & 0.303 \worse{-1.85} & 13694 \worse{1.71} \\
& MS & \second{0.970 \better{1.03}} & \second{1031 \better{-38.04}} & \second{0.717 (0.00)} & 12109 \better{-17.84} & 0.591 \worse{-7.87} & 4912 \better{-19.58} & \second{0.314 \better{1.85}} & \second{11760 \better{-12.66}} \\
\midrule
\multirow{6}{*}{Qwen3-14B} & Vanilla & \best{0.967} & 1214 & \best{0.767} & 13071 & 0.591 & 4514 & 0.326 & 12457 \\
& \textbf{RIFT} & \second{0.965 \worse{-0.16}} & \second{1031 \better{-15.07}} & \second{0.750 \worse{-2.17}} & \best{11177 \better{-14.49}} & \second{0.646 \better{9.40}} & \best{3250 \better{-28.00}} & \second{0.337 \better{3.51}} & \best{9792 \better{-21.39}} \\
& CAA & 0.836 \worse{-13.49} & 1193 \better{-1.73} & 0.717 \worse{-6.52} & 12475 \better{-4.56} & \best{0.657 \better{11.11}} & 5112 \worse{13.25} & 0.259 \worse{-20.61} & 12452 \better{-0.04} \\
& ES & 0.874 \worse{-9.57} & 1137 \better{-6.34} & 0.683 \worse{-10.87} & 13021 \better{-0.38} & 0.596 \better{0.85} & 4410 \better{-2.30} & 0.296 \worse{-9.21} & 11386 \better{-8.60} \\
& SEAL & 0.954 \worse{-1.33} & 1039 \better{-14.42} & 0.650 \worse{-15.22} & 11700 \better{-10.49} & 0.576 \worse{-2.56} & 4711 \worse{4.36} & \best{0.344 \better{5.70}} & 14102 \worse{13.21} \\
& MS & 0.960 \worse{-0.71} & \best{1029 \better{-15.24}} & \best{0.767 (0.00)} & \second{11199 \better{-14.32}} & \second{0.646 \better{9.40}} & \second{3446 \better{-23.66}} & 0.327 \better{0.44} & \second{9881 \better{-20.68}} \\
\bottomrule
\end{tabular}
\caption{Main results across models and benchmarks. Each cell reports the absolute value, followed in parentheses by the percentage change relative to Vanilla. Llama-8B denotes DeepSeek-R1-Distill-Llama-8B; Phi-4 denotes Phi-4-Mini-Reasoning (4B); ES and MS denote Efficiency Steering and Manifold Steering, respectively. Higher accuracy and lower median generated-token counts are better. Blue and red indicate improvements and regressions, respectively; signs and metric arrows provide the same information without color. Boldface and underlining mark the best and second-best results within each model-benchmark pair, respectively.}
\label{tab:main-results}
\end{table*}

\paragraph{Main results.}
Table~\ref{tab:main-results} shows that RIFT reduces median tokens in all 16 model--benchmark settings while improving accuracy in 13, including 3 of 4 models on both GSM8K and AIME 24/25. Qwen3-14B shows only small regressions (\(0.16\%\) on GSM8K, \(2.17\%\) on AIME) alongside \(15.07\%\) and \(14.49\%\) token savings; the only larger drop is Qwen3-8B on GPQA-Diamond (\(-5.51\%\) accuracy with \(-32.06\%\) tokens). Overall, efficiency gains are consistent across models and domains without systematic accuracy loss.

It is worth noting that vanilla decoding of Phi-4 on AIME 24/25 hits the 32,768-token limit on 51/60 items (versus 0/60 for RIFT), so it does not reflect unconstrained length; on those 51 capped items, accuracy improves from 2/51 to 5/51 (4 fixes, 1 regression), while RIFT cuts median length by 91.56\% and raises overall accuracy by 20.00\%.

\paragraph{Cross-domain transfer.}
For every steering method, we construct a model-specific direction using only the GSM8K training set and then keep it fixed across all benchmarks; no method uses target-domain traces for direction construction. This shared protocol makes GPQA-Diamond and LiveCodeBench direct tests of cross-domain transfer. RIFT's improvements on both datasets show that its GSM8K-derived direction generalizes beyond grade-school mathematics. This transfer is consistent with the same-trace construction reducing task- and answer-specific variation and capturing a transition from post-answer continuation to natural finalization that recurs across domains. Under this cross-domain setting, RIFT provides the most consistent joint accuracy--efficiency trade-off. Manifold Steering sometimes attains higher accuracy but can require more computation, while CAA, Efficiency Steering, and SEAL often obtain larger token reductions at the cost of correctness. RIFT more consistently shortens generations while preserving or improving accuracy, including on scientific reasoning and code generation tasks absent from direction construction.

\begin{figure*}[!t]
\centering
\includegraphics[width=\textwidth]{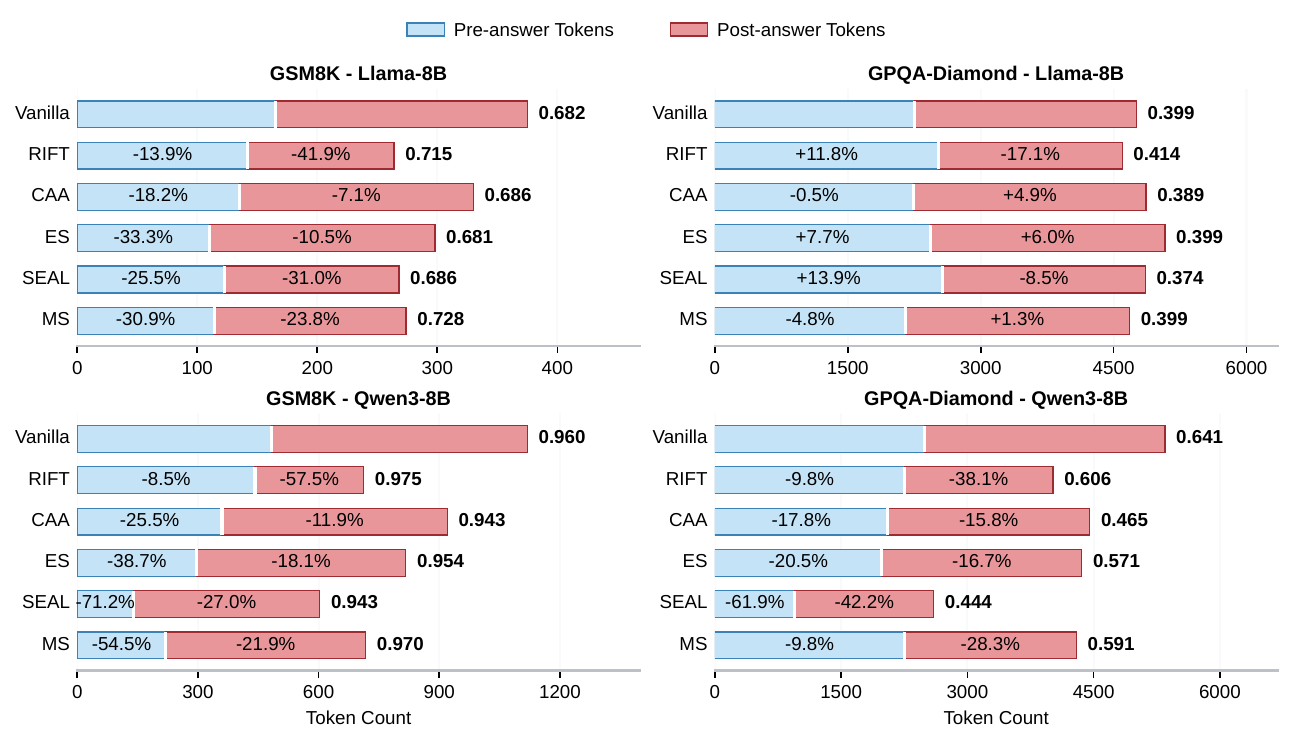}
\caption{Phase-level decomposition of generations from DS-Llama-8B and Qwen3-8B on GSM8K and GPQA-Diamond. Within each model--benchmark panel, the phase analysis uses the paired common-correct subset: instances answered correctly by Vanilla and all five steering methods. For each method, every generation is split at its own first stable correct answer. Percentages report segment-wise changes relative to Vanilla on the same subset; bolded values report full-test accuracy from Table~\ref{tab:main-results}. ES and MS denote Efficiency Steering and Manifold Steering, respectively.}
\label{fig:post-answer-savings}
\end{figure*}

\paragraph{Where are tokens saved?}
Figure~\ref{fig:post-answer-savings} shows the token saving pattern across both models and benchmarks. On GSM8K and GPQA-Diamond, RIFT reduces post-answer continuation by 41.9\% and 17.1\% for DS-Llama-8B, and by 57.5\% and 38.1\% for Qwen3-8B, respectively. In three panels, its pre-answer reduction is much smaller than its post-answer, ranging from 8.5\% to 13.9\%. RIFT provides the largest post-answer reduction in three of the four panels. The exception is Qwen3-8B GPQA-Diamond, where SEAL reduces post-answer tokens by 42.2\% compared with RIFT's 38.1\%, but also removes 61.9\% of pre-answer computation and lowers full-test accuracy to 0.444, versus a 9.8\% pre-answer reduction and 0.606 accuracy for RIFT. These results are consistent with RIFT concentrating savings on post-answer continuation while preserving pre-answer computation.

\subsection{Ablation Study}

We ablate RIFT direction construction on Qwen3-8B (GSM8K and GPQA-Diamond): state-only sets \(\beta=0\), displacement-only uses \(v_{\mathrm{disp}}^{(l)}\) alone, and shuffled-pair matches each rumination window with a random trace's exit window, preserving marginal phase distributions while breaking within-trace pairing.

\begin{table}[t]
\centering
\small
\setlength{\tabcolsep}{2.5pt}
\begin{tabular}{@{}lcccc@{}}
\toprule
& \multicolumn{2}{c}{GSM8K} & \multicolumn{2}{c}{GPQA-Diamond} \\
\cmidrule(lr){2-3}\cmidrule(lr){4-5}
Method & Acc. \(\uparrow\) & Tokens \(\downarrow\) & Acc. \(\uparrow\) & Tokens \(\downarrow\) \\
\midrule
Full RIFT          & \textbf{0.975} & \textbf{1,264}  & \textbf{0.606} & \textbf{4,150} \\
State-only RIFT    & 0.970          & 1,278           & 0.601          & 4,502 \\
Displacement-only  & 0.963          & 22,206          & 0.581          & 7,330 \\
Shuffled-pair RIFT & 0.960          & 1,266           & 0.510          & 5,479 \\
\bottomrule
\end{tabular}
\caption{Direction-construction ablation for Qwen3-8B.}
\label{tab:ablation-results}
\end{table}

Full RIFT achieves the highest accuracy and fewest median tokens on both datasets. State-only trails by 0.005 accuracy on both (+14 tokens on GSM8K, +352 on GPQA-Diamond); although displacement gains are modest on Qwen3-8B, cross-model validation sweeps (Appendix) show large accuracy gains on DS-Llama-8B (0.550 to 0.696) and Phi-4 (0.916 to 0.962). Displacement-only steering yields much longer traces, confirming its auxiliary role. Shuffling pairs drops accuracy by 0.015 on GSM8K and 0.096 on GPQA-Diamond (+1,329 tokens), showing that same-trace pairing isolates a more transferable finalization direction. Additional studies appear in the appendix.

\section{Limitations}

RIFT builds directions only from correct traces with parsable stable answers and detectable reflection, which reduces noise but narrows coverage and may underrepresent subtler rumination patterns. Moreover, identifying \(t_i^{\mathrm{stable}}\) during construction requires ground truth. While the fixed-start policy removes this oracle requirement at inference, a predetermined start may precede convergence on harder problems and suppress productive reasoning; an adaptive, ground-truth-free trigger could mitigate this trade-off.

\section{Conclusion}

We reframe reasoning efficiency as a finalization problem rather than generic length compression, and introduce RIFT, a training-free method that estimates a finalization direction by contrasting post-answer rumination and natural-exit windows within the same trace. Across models and domains, RIFT shortens generations while preserving or improving accuracy in most settings and transfers out-of-domain without denoising. Phase-level analysis shows savings concentrate after answer stabilization while preserving pre-answer reasoning. Future work can pair this direction with adaptive, convergence-aligned triggers.

\section*{Acknowledgments}
We thank the anonymous reviewers for their constructive feedback and helpful comments. This work was supported by the Xi'an Jiaotong-Liverpool University Postgraduate Research Support (PGRS) grant FOSA2312001.

\bibliography{bibliography}

\clearpage
\appendix

\section{Additional Implementation Details}

This appendix records the implementation choices used in the main protocol. The presentation follows the same ordering as the method: trace collection and filtering, window and direction construction, steering, and evaluation controls.

\subsection{Trace Collection}
\label{app:phase1}

As stated in Method section, we used the GSM8K training set for trace collection, each question is rendered with the model's chat template and the following user instruction:

\begin{mycodebox}
\scriptsize
\texttt{\textless|im\_start\textgreater user} \\
\texttt{Please reason step by step, and put your} \\
\texttt{final answer within \textbackslash boxed\{\}.}
\texttt{Question:} \\
\texttt{\{question\}\textless|im\_end\textgreater} \\
\texttt{\textless|im\_start\textgreater assistant}
\end{mycodebox}

Each model samples a complete reasoning trace under the decoding policy provided by the model developers. 

\subsection{Filtering}
\label{app:filtering}

The trace filter is designed for precision. It accepts a trace only when the final answer matches the ground truth, an earlier answer-like span also matches the ground truth, that span has low entropy under teacher-forced replay, a reflection marker appears soon after the span, enough post-answer continuation remains to form \(R_i\), and later explicit answer mentions stay consistent. Table~\ref{tab:phase1-patterns} lists the phrase inventories used to localize candidate answer and reflection spans; these phrases do not determine correctness by themselves.

\begin{table*}[tb]
\centering
\small
\begin{tabular}{ll}
\toprule
Answer-prefix phrases & Reflection-marker phrases \\
\midrule
\texttt{the answer is} & \texttt{wait} \\
\texttt{answer is} & \texttt{let me check} \\
\texttt{total is} & \texttt{let's check} \\
\texttt{result is} & \texttt{verify} \\
\texttt{in all} & \texttt{double-check} \\
\texttt{in total} & \texttt{let me verify} \\
\texttt{altogether} & \texttt{make sure} \\
\texttt{so} & \texttt{actually} \\
\texttt{overall} & \texttt{however} \\
\texttt{therefore} & \texttt{alternatively} \\
\texttt{the final answer is} & \texttt{let me recalculate} \\
\texttt{final answer:} & \texttt{recompute} \\
\texttt{answer:} & \texttt{check again} \\
\texttt{therefore, the answer is} & \texttt{but wait} \\
\texttt{so the answer is} & \texttt{double check} \\
\texttt{thus, the answer is} & \texttt{recheck} \\
\texttt{hence, the answer is} & \texttt{re-check} \\
\texttt{we get the answer} & \texttt{hold on} \\
\texttt{this gives the answer} & \texttt{to be sure} \\
\texttt{so our answer is} & \texttt{let's see} \\
 & \texttt{let's review} \\
 & \texttt{hmm} \\
 & \texttt{let me redo} \\
\bottomrule
\end{tabular}
\caption{Phrase inventories used by the trace filter. The parser combines these patterns with answer normalization, numeric equivalence, entropy checks, and later-answer consistency.}
\label{tab:phase1-patterns}
\end{table*}

The configuration uses a 25-token for both the search window of answer-prefix and reflection markers before and after \(t_i^{\mathrm{stable}}\). The confidence gate accepts a candidate answer span only when its mean token entropy and last-token entropy are at most \(\tau_H=0.5\) under teacher-forced replay, and rejects spans whose maximum answer-token entropy exceeds \(\tau_{\max}=0.8\). The post-answer continuation gate requires
\[
t_i^{\mathrm{end}} - t_i^{\mathrm{stable}} > \Delta_{\min},
\qquad
\Delta_{\min}=128 .
\]
Algorithm~\ref{alg:phase1-gate} summarizes the filtering gate.

\begin{algorithm}[tb]
\caption{Trace Gate for Accepted Rumination Examples}
\label{alg:phase1-gate}
\begin{algorithmic}[1]
\STATE \textbf{Input:} frozen trace \(y_i\), ground-truth answer \(a_i\), thresholds \(\tau_H=0.5\), \(\tau_{\max}=0.8\), \(\Delta_{\min}=128\)
\STATE Parse the final answer after the reasoning block.
\IF{the final answer does not match \(a_i\)}
    \STATE reject the trace.
\ENDIF
\STATE Search the reasoning block for boxed or numeric candidate answer spans.
\FOR{each candidate span in generation order}
    \STATE Check whether an answer-prefix phrase occurs within the local context window.
    \IF{the candidate does not match \(a_i\) or lacks conclusion context}
        \STATE continue to the next candidate.
    \ENDIF
    \STATE Replay the trace with teacher forcing and compute entropy over the candidate answer tokens.
    \IF{mean entropy \(> \tau_H\), last-token entropy \(> \tau_H\), or maximum entropy \(> \tau_{\max}\)}
        \STATE continue to the next candidate.
    \ENDIF
    \STATE Set \(t_i^{\mathrm{stable}}\) to the end of the candidate answer span.
    \STATE Search for the first reflection marker within 25 tokens after \(t_i^{\mathrm{stable}}\).
    \IF{no reflection marker is found}
        \STATE reject the trace.
    \ENDIF
    \IF{\(t_i^{\mathrm{end}} - t_i^{\mathrm{stable}} \leq \Delta_{\min}\)}
        \STATE reject the trace.
    \ENDIF
    \STATE Parse later explicit answer mentions.
    \IF{any later explicit answer disagrees with \(a_i\)}
        \STATE reject the trace.
    \ENDIF
    \STATE accept the trace and return \(t_i^{\mathrm{stable}}\), reflection index \(r_i\), and \(t_i^{\mathrm{end}}\).
\ENDFOR
\STATE reject the trace if no candidate passes all gates.
\end{algorithmic}
\end{algorithm}

\subsection{Window and Direction Configuration}
\label{app:phase2}

For the main RIFT configuration, the rumination window \(R_i\) uses \(r_{\mathrm{window}}=5\) generated tokens with a guard gap \(r_{\mathrm{guard}}=1\), and the exit window \(E_i\) uses \(e_{\mathrm{window}}=5\) generated tokens with guard gap \(e_{\mathrm{guard}}=1\). The guard gaps separate the averaged hidden states from answer strings, reflection markers, and end-of-reasoning delimiters. This reduces the chance that the direction encodes local formatting artifacts rather than the transition from post-answer rumination to natural finalization.

After teacher-forced replay, RIFT computes the primary state contrast and auxiliary finite-difference displacement contrast described in the Method section of the main text. Each trace-level contrast is normalized before aggregation, and the aggregated state and displacement vectors are normalized again before forming \(v_{\mathrm{RIFT}}^{(l)}(\beta)\). For the main configuration, both windows contain five contiguous positions, so the denominator in the displacement definition is four. For each model, we process rollouts in a randomly ordered construction pool until 500 traces pass all gates. If fewer than 500 traces are available after exhausting the pool, we use all accepted traces.

\subsection{Steering and Evaluation Controls}
\label{app:phase3}

The evaluation implementation uses a fixed generated-token start rule shared by all steering methods. Let \(g\) denote the number of generated tokens before the current forward pass. Steering is inactive while \(g < g_{\mathrm{start}}\) and active when
\[
g \geq g_{\mathrm{start}} .
\]
During active calls, the hook modifies only the final-position hidden state at the selected layer:
\[
h_t^{(l)}
\leftarrow
h_t^{(l)} + \lambda \|h_t^{(l)}\|_2 \, v^{(l)} .
\]
For RIFT, \(v^{(l)} = v_{\mathrm{RIFT}}^{(l)}(\beta)\) with \(\|v^{(l)}\|_2 = 1\) and no post-hoc renormalization, so \(\lambda\) specifies the perturbation magnitude as a fraction of \(\|h_t^{(l)}\|_2\). The same start rule, direction-construction set, number of construction examples, and intervention schedule are used for RIFT and the latent-steering baselines. This shared protocol keeps the comparison focused on the extracted direction rather than on different intervention schedules.

The protocol does not use \(t_i^{\mathrm{stable}}\) at inference time. The stable-answer point is used only for direction construction and diagnostic analysis after generation. This constraint is important: RIFT is evaluated as a fixed finalization direction, not as an oracle that knows when the current answer has stabilized.

\subsection{Baselines}
\label{app:baselines}

The main comparison includes training-free latent steering methods that use the same intervention interface as RIFT but derive their steering directions from different contrastive signals. All baseline directions are constructed from GSM8K training rollouts under the same construction budget as RIFT and are evaluated using the shared steering protocol described above. This design standardizes the intervention schedule, validation procedure, hyperparameter search budget, and decoding setup---controlling the layer- and strength-selection protocol rather than forcing shared \((l,\lambda)\) parameters---so that the comparison primarily reflects differences in the estimated steering direction.

\paragraph{CAA: short-versus-long trace contrast.}
Contrastive Activation Addition (CAA) \cite{rimsky2024steering} is instantiated as a generic length-based steering baseline. For each prompt, multiple candidate traces are generated under the fixed construction-time decoding policy. Prompt-level pairs are retained when the length gap between the shortest and longest valid traces exceeds the acceptance threshold. Hidden states from the short and long traces are averaged separately, and the steering direction is defined as
\[
v_{\mathrm{CAA}}^{(l)}
=
\mu_{\mathrm{short}}^{(l)}
-
\mu_{\mathrm{long}}^{(l)} .
\]
This baseline tests whether a broad short-trace direction is sufficient for reducing reasoning length, without explicitly distinguishing post-answer rumination from productive reasoning.

\paragraph{Efficiency Steering: efficient-versus-verbose population contrast.}
Efficiency Steering \cite{zhao2025exploring} constructs a direction from population-level differences between efficient and verbose reasoning traces. Construction traces are ranked by generated length. The shortest valid traces form the efficient subset, and the longest valid traces form the verbose subset. The layer-wise steering direction is computed as
\[
v_{\mathrm{Eff}}^{(l)}
=
\mu_{\mathrm{efficient}}^{(l)}
-
\mu_{\mathrm{verbose}}^{(l)} .
\]
Unlike CAA, which forms prompt-level short--long pairs, this baseline estimates a global efficient-reasoning direction from length-stratified groups. It therefore tests whether RIFT's gains can be explained by a general efficient-versus-verbose contrast.

\paragraph{SEAL: execution--reflection contrast.}
SEAL \cite{chen2025seal} uses phase-level structure inside reasoning traces. Following its phase-labeling procedure, each trace is segmented into execution, reflection, and transition phases. Hidden states are averaged within each phase type, and the steering direction favors execution-oriented reasoning over reflective or transitional content:
\[
v_{\mathrm{SEAL}}^{(l)}
=
\mu_{\mathrm{execution}}^{(l)}
-
\frac{1}{2}
\left(
\mu_{\mathrm{reflection}}^{(l)}
+
\mu_{\mathrm{transition}}^{(l)}
\right).
\]
This baseline tests whether reducing reflective reasoning in general is sufficient, as opposed to targeting the specific post-answer rumination-to-finalization transition used by RIFT.

\paragraph{Manifold Steering: denoised overthinking.}
This method \cite{huang2026mitigating} estimates an overthinking-related direction and applies a manifold-based denoising step before intervention. A redundant set is formed from long traces containing reflection markers, while a concise set is formed from short traces without reflection markers. Each trace is summarized by its hidden representation, the raw concise-versus-redundant contrast is computed, and the resulting direction is projected or denoised according to the manifold-steering procedure before being used for activation intervention. This baseline tests whether RIFT improves over a denoised representation of broad overthinking behavior.

\paragraph{Shared evaluation protocol.}
For all baselines, the original vector-construction logic is preserved as closely as possible, including the intended direction orientation. Public implementations are used when available (CAA, SEAL); otherwise, the corresponding method is reimplemented from the published description (Efficiency Steering, Manifold Steering), with implementation assumptions reported in the supplementary material. After construction, ES, SEAL, and MS receive the same \((l,\lambda)\) tuning budget as RIFT and are each tuned independently on the 500-item GSM8K validation split. Because CAA does not originally target reasoning efficiency, it uses RIFT's selected \((l,\lambda)\) as a controlled short--long baseline. Table~\ref{tab:selected-hyperparams} lists the resulting per-model hyperparameters for RIFT and all baselines. This avoids turning the baselines into RIFT ablations while ensuring that differences in performance are attributable mainly to the contrastive signal used to estimate the steering direction.

\begin{table*}[t]
\centering
\small
\begin{tabular}{lcccc}
\toprule
Method & DS-Llama-8B & Phi-4 & Qwen3-8B & Qwen3-14B \\
\midrule
RIFT \((l,\beta,\lambda)\) & \((32, 0.1, 0.1)\) & \((25, 0.1, 0.2)\) & \((30, 0.3, 0.2)\) & \((35, 0.2, 0.2)\) \\
CAA \((l,\lambda)\)        & \((32, 0.1)\)      & \((25, 0.2)\)      & \((30, 0.2)\)      & \((35, 0.2)\)      \\
ES \((l,\lambda)\)         & \((32, 0.1)\)      & \((25, 0.2)\)      & \((36, 0.2)\)      & \((30, 0.1)\)      \\
SEAL \((l,\lambda)\)       & \((25, 0.2)\)      & \((25, 0.2)\)      & \((30, 0.3)\)      & \((30, 0.1)\)      \\
MS \((l,\lambda)\)         & \((25, 0.1)\)      & \((25, 0.2)\)      & \((30, 0.1)\)      & \((30, 0.3)\)      \\
\bottomrule
\end{tabular}
\caption{Selected steering hyperparameters across all evaluated models. RIFT, Efficiency Steering (ES), SEAL, and Manifold Steering (MS) are each tuned independently on the same 500-item GSM8K validation split under the same search budget; CAA uses RIFT's selected \((l,\lambda)\) as a controlled short--long baseline.}
\label{tab:selected-hyperparams}
\end{table*}

Together, these baselines separate four alternatives to RIFT: generic short-trace steering, population-level efficiency steering, phase-level reflection suppression, and denoised overthinking steering.

\section{Additional Results}

\subsection{Ablation Study}

\begin{figure*}[t]
\centering
\includegraphics[width=\textwidth]{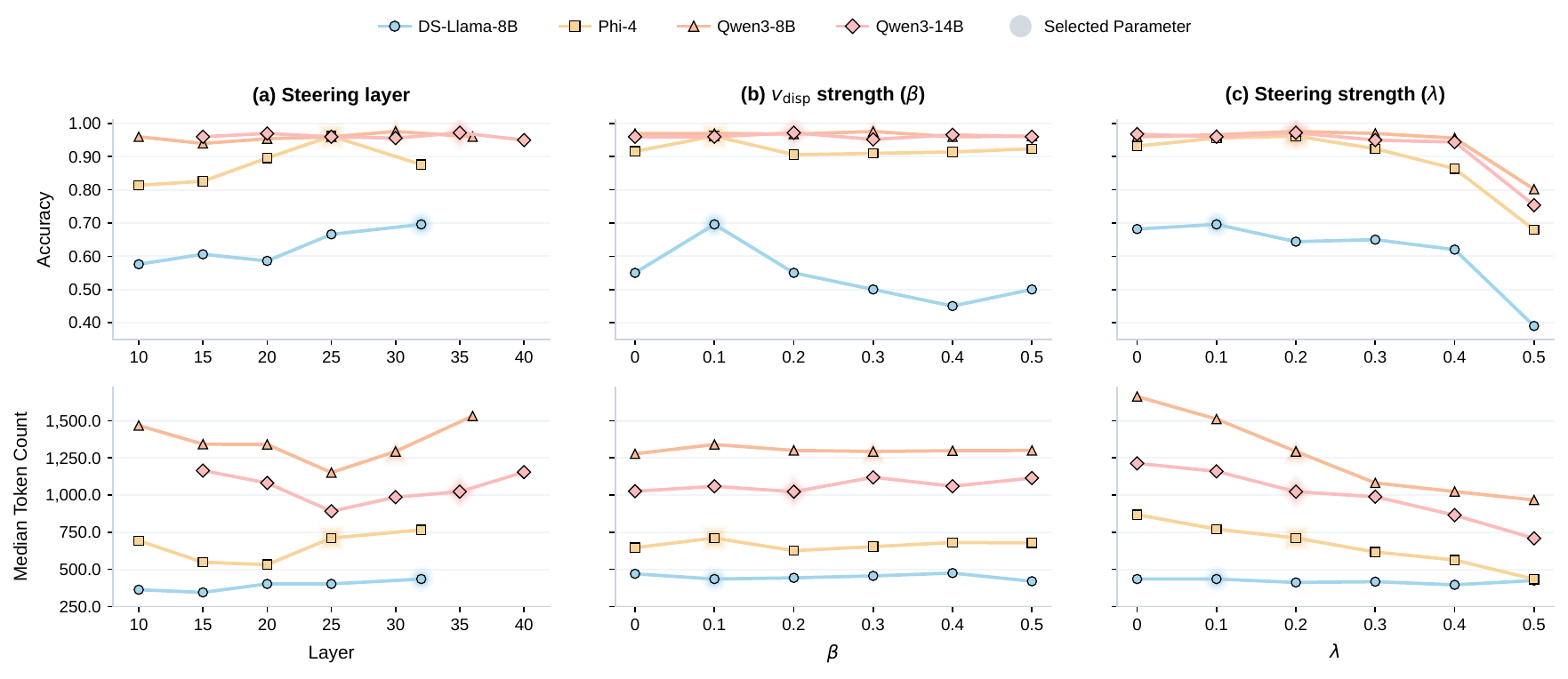}
\caption{Hyperparameter sensitivity of RIFT on GSM8K validation data. The top row reports accuracy and the bottom row reports median generated-token count when varying (a) the steering layer \(l\), (b) the auxiliary displacement weight \(\beta\) in \(v_{\mathrm{RIFT}}^{(l)}=\mathrm{norm}(v_{\mathrm{state}}^{(l)}+\beta v_{\mathrm{disp}}^{(l)})\), and (c) the intervention strength \(\lambda\). Each sweep changes one hyperparameter while fixing the remaining two at their model-specific selected values. Colored curves denote the four evaluated models; highlighted markers indicate the configurations used in the main experiments. Higher accuracy and fewer tokens are preferred jointly.}
\label{fig:ablation}
\end{figure*}

We study the three hyperparameters that determine how the fixed RIFT direction is applied: the intervention layer \(l\), the auxiliary displacement weight \(\beta\), and the steering strength \(\lambda\). Figure~\ref{fig:ablation} reports accuracy and median generated-token count on a fixed 500-question calibration subset drawn from the same GSM8K training split (validation set) for all four models. The calibration questions are drawn from the GSM8K training split and may overlap with questions used for direction construction. We use this subset only for construction-time hyperparameter selection. The official GSM8K test set and downstream evaluation benchmarks are excluded from both direction construction and hyperparameter calibration.

Each sweep varies one hyperparameter while holding the other two at the model's selected values. We select configurations by the accuracy--efficiency Pareto trade-off rather than by token count alone, since an intervention that obtains short traces by truncating productive reasoning is not a successful finalization method. Overall, RIFT is stable near the selected settings, but the sweep also exposes a consistent boundary: stronger intervention can further reduce generation length, whereas overly strong or poorly placed steering degrades accuracy. The selected configurations are \((l,\beta,\lambda)=(32,0.1,0.1)\) for DS-Llama-8B, \((25,0.1,0.2)\) for Phi-4-Mini-Reasoning, \((30,0.3,0.2)\) for Qwen3-8B, and \((35,0.2,0.2)\) for Qwen3-14B.

\paragraph{Steering layer selection.}
The best layer lies in the middle-to-late portion of each network, but its absolute index scales with model architecture. DS-Llama-8B improves from 0.576--0.666 accuracy at layers 10--25 to 0.696 at layer 32. Phi-4 similarly rises from 0.814 at layer 10 to 0.962 at layer 25, before falling to 0.876 at layer 32. The Qwen models are less sensitive in accuracy, but their token counts vary substantially: Qwen3-8B maintains 0.940--0.976 accuracy across layers 10--36 while its median length ranges from 1,152 to 1,533 tokens, and Qwen3-14B maintains 0.950--0.972 accuracy across layers 15--40 while ranging from 891 to 1,165 tokens. We select layers 30 and 35 for Qwen3-8B and Qwen3-14B, respectively, because they provide a conservative accuracy--efficiency balance rather than the shortest generation in isolation. These results indicate that the finalization direction is not confined to a single exact layer, particularly for Qwen, but steering too early can act on representations that have not yet formed a sufficiently stable high-level transition signal. Conversely, the Phi-4 degradation at its final tested layer shows that later is not uniformly better. Layer selection is therefore architecture-dependent and should be determined on held-out data.

\paragraph{Auxiliary displacement weight (\(\beta\)).}
The \(\beta\) sweep measures the contribution of the auxiliary finite-difference displacement component relative to the primary state contrast. Setting \(\beta=0\) yields the state-only direction. A small nonzero displacement contribution has the largest effect for DS-Llama-8B: accuracy increases from 0.550 at \(\beta=0\) to 0.696 at \(\beta=0.1\), but drops to 0.550 or below for \(\beta\geq0.2\). Phi-4 shows a smaller version of the same pattern, reaching 0.962 at \(\beta=0.1\) compared with 0.916 for the state-only direction. For Qwen3-8B and Qwen3-14B, accuracy ranges from 0.960--0.976 and 0.952--0.972, respectively, indicating that the state contrast already captures most of the usable finalization signal. Moderate weights provide the selected operating points: \(\beta=0.3\) gives Qwen3-8B its highest accuracy (0.976) and lowest median length among settings with that accuracy, while \(\beta=0.2\) gives Qwen3-14B 0.972 accuracy with 1,023 median tokens. The displacement component therefore serves as a model-dependent auxiliary refinement. Larger weights lower DS-Llama validation accuracy in this sweep, while the Qwen models remain less sensitive across the tested range.

\paragraph{Steering strength (\(\lambda\)).}
The steering-strength sweep reveals the clearest accuracy--efficiency frontier. Increasing \(\lambda\) generally shortens generations, but sufficiently strong interventions begins to suppress reasoning needed to preserve correctness. For Phi-4, median length falls from 771 tokens at \(\lambda=0.1\) to 434 at \(\lambda=0.5\), while accuracy declines from 0.956 to 0.680. The Qwen models show the same boundary: Qwen3-8B decreases from 1,512 to 967 tokens over this range, but its accuracy falls sharply to 0.802 at \(\lambda=0.5\); Qwen3-14B decreases from 1,160 to 709 tokens, with accuracy falling to 0.754. DS-Llama-8B is particularly sensitive: \(\lambda=0.1\) attains 0.696 accuracy, whereas values from 0.2 to 0.5 reduce accuracy to 0.650 or lower despite only modest additional token savings. We therefore use \(\lambda=0.1\) for DS-Llama-8B and \(\lambda=0.2\) for the other models. At these settings, steering is strong enough to bias generation toward finalization without crossing into aggressive compression. The steep token reductions at larger \(\lambda\) should not be interpreted as improvements, because they coincide with substantial accuracy loss and are consistent with premature finalization rather than selective removal of post-answer rumination.

\subsection{Sensitivity to the Intervention Start Point}

The main experiments begin steering after 50 generated tokens. This fixed-start protocol controls the intervention schedule across methods, but raises the question of whether RIFT depends on knowing a precise moment at which steering should begin. We therefore vary the start point from 0 to 100 generated tokens for Qwen3-8B on a fixed 500-question calibration subset drawn from the same GSM8K training split (validation set) while keeping the direction, layer, \(\beta\), and \(\lambda\) fixed. Table~\ref{tab:start-point} reports the resulting accuracy and median generation length.

\begin{table}[t]
\centering
\small
\begin{tabular}{lccc}
\toprule
Model & Start token & Accuracy & Median tokens \\
\midrule
\multirow{5}{*}{Qwen3-8B}
  & 0   & 0.970 & \textbf{1,221} \\
  & 25  & 0.968 & 1,262 \\
  & 50  & \textbf{0.976} & 1,294 \\
  & 75  & 0.966 & 1,294 \\
  & 100 & 0.968 & 1,283 \\
\bottomrule
\end{tabular}
\caption{Sensitivity of RIFT to the intervention start point for Qwen3-8B on GSM8K. Start token 0 applies steering from the first generated token; the remaining rows delay activation by the indicated number of generated tokens. The RIFT direction and all other hyperparameters are held fixed. Higher accuracy and fewer median generated tokens are preferred.}
\label{tab:start-point}
\end{table}

Performance is stable across the tested interval. Accuracy ranges only from 0.966 to 0.976, a maximum absolute difference below one percentage point, while median length ranges from 1,221 to 1,294 tokens. Beginning at token 0 produces the shortest median generation but slightly lower accuracy than the 50-token setting. Delaying activation to 75 or 100 tokens does not recover accuracy and modestly increases generation length, because a larger prefix is produced before the finalization direction can affect decoding. Based on the validation accuracy-efficiency trade-off, we select a start point of 50 generated tokens. This value is subsequently fixed for all test-set evaluations.

More importantly, the narrow variation across start points indicates that RIFT does not require a precisely timed estimate of answer stabilization to be effective. This is consistent with the intended fixed-direction formulation: the intervention biases generation toward natural finalization without using the retrospectively identified stable-answer point as an inference-time oracle.

\subsection{Ablation of Trace-Gate Filtering Conditions}
\label{app:filter-ablation}

Of the six filtering conditions in Phase~1, (ii) an early conclusion-like answer span and (iv) a subsequent reflection marker are structurally required to locate \(t_i^{\mathrm{stable}}\) and the rumination window \(R_i\). To verify that the remaining four gates are necessary to isolate post-answer rumination rather than general reflection, we ablate each gate individually on Qwen3-8B and evaluate on the GSM8K test set. Table~\ref{tab:filter-ablation} reports the results.

\begin{table}[t]
\centering
\small
\setlength{\tabcolsep}{4pt}
\begin{tabular}{@{}lcc@{}}
\toprule
Filtering Variant & Accuracy \(\uparrow\) & Median Tokens \(\downarrow\) \\
\midrule
Full RIFT & \textbf{0.975} & 1,264 \\
Incorrect-answer traces only & 0.958 & 1,707 \\
Without entropy gate & 0.961 & 1,276 \\
Without \(\Delta_{\min}\) gate & 0.956 & 1,650 \\
Allow later answer change & 0.958 & \textbf{1,248} \\
\bottomrule
\end{tabular}
\caption{Ablation of the four non-structural trace-gate filtering conditions on Qwen3-8B / GSM8K. Removing any gate reduces accuracy by 1.4--1.9 percentage points relative to the full filter.}
\label{tab:filter-ablation}
\end{table}

Every ablated variant lowers accuracy by 1.4--1.9 percentage points relative to the full gate (from 0.975 to 0.956--0.961), and constructing directions from incorrect traces or removing the \(\Delta_{\min}\) gate also substantially increases median generation length (1,707 and 1,650 tokens versus 1,264). Without the correctness, entropy, and later-answer consistency gates, the filter admits uncertain mid-trace reflection rather than settled answers, confirming that all gates are needed to isolate post-answer rumination.

\section{Additional Discussion}

\subsection{Trace-Gate Coverage and Rejection Modes}
\label{app:trace-gate-analysis}

Table~\ref{tab:trace-gate-outcomes} separates trace-filter coverage from the reasons that examined rollouts are rejected. For each model, we process rollouts until 500 traces pass every gate or the construction pool is exhausted. The acceptance percentage is therefore the \emph{construction yield} among examined rollouts, not an estimate of rumination prevalence or a quality score for the accepted traces. The five rejection columns form a mutually exclusive partition of the rollouts that do not pass the gate.

\begin{table*}[t]
\centering
\small
\setlength{\tabcolsep}{5pt}
\begin{tabular}{lccccccc}
\toprule
&&& \multicolumn{5}{c}{\textbf{Rejection reason, count (\% of processed)}} \\
\cmidrule(lr){4-8}
\textbf{Model}
& \textbf{Processed}
& \shortstack{\textbf{Accepted}\\\textbf{(yield)}}
& \shortstack{\textbf{Final}\\\textbf{wrong}}
& \shortstack{\textbf{No valid}\\\textbf{early conclusion}}
& \shortstack{\textbf{No}\\\textbf{reflection}}
& \shortstack{\textbf{Too}\\\textbf{short}}
& \textbf{Other} \\
\midrule
DS-Llama-8B
& 7,473
& 141 (1.89\%)
& 2,387 (31.94\%)
& 2,546 (34.07\%)
& 2,388 (31.96\%)
& 8 (0.11\%)
& 3 (0.04\%) \\

Phi-4
& 786
& 500 (63.61\%)
& 67 (8.52\%)
& 6 (0.76\%)
& 184 (23.41\%)
& 28 (3.56\%)
& 1 (0.13\%) \\

Qwen3-8B
& 602
& 500 (83.06\%)
& 32 (5.32\%)
& 10 (1.66\%)
& 39 (6.48\%)
& 21 (3.49\%)
& 0 \\

Qwen3-14B
& 612
& 500 (81.70\%)
& 28 (4.58\%)
& 14 (2.29\%)
& 58 (9.48\%)
& 12 (1.96\%)
& 0 \\
\bottomrule
\end{tabular}
\caption{Trace-gate coverage and mutually exclusive rejection outcomes during direction construction. Each rejection cell reports its count and percentage of processed rollouts. Processing stops after 500 traces have been accepted or when the construction pool is exhausted. DS-Llama-8B abbreviates DeepSeek-R1-Distill-Llama-8B; ``Other'' denotes a missing reasoning delimiter or entropy-gate failure.}
\label{tab:trace-gate-outcomes}
\end{table*}

Construction yield varies substantially across models. Phi-4 and the two Qwen3 models reach the 500-trace construction quota after processing 602--786 rollouts, corresponding to observed yields of 63.61--83.06\%. In contrast, DS-Llama-8B yields 141 accepted traces after all 7,473 available rollouts are examined, corresponding to a yield of 1.89\%. Its rejected rollouts are divided almost evenly among incorrect final answers, the absence of a valid earlier conclusion, and the absence of an explicit reflection marker. The lower yield therefore does not arise from a single filtering criterion. Instead, it reflects differences in task correctness and in how models explicitly express intermediate conclusions and subsequent reflection under the conservative parser.

These yields should not be interpreted as estimates of the prevalence of post-answer rumination. Processing stops once the 500-trace quota is reached, except when the available rollout pool is exhausted, and the gate is intentionally designed for selective construction rather than exhaustive detection. Moreover, a rejected rollout may still contain redundant post-answer continuation. It may be excluded because the earlier answer is not expressed in a parsable conclusion form, the reflective continuation does not contain a recognized marker, the continuation is too short to construct the required windows, or the final answer is incorrect. The gate therefore trades coverage for a cleaner set of within-trace contrasts. Despite the substantially smaller DS-Llama-8B construction set, its resulting direction remains effective on unseen evaluation traces: using only 141 accepted construction traces, RIFT reduces the median generation length by 1.15\% on GSM8K while improving accuracy from 0.682 to 0.715.

\paragraph{Role of lexical-marker filtering.}
Recent work has shown that keyword-detected reasoning boundaries can be behaviorally unstable when each keyword occurrence is treated directly as evidence of an intrinsic reasoning transition \cite{zhuang2026reliablecontrolpointselectionsteering}. RIFT does not make this assumption. Lexical markers are used only to localize a \emph{candidate} post-answer reflection region within a completed trace; a keyword match alone is never sufficient for acceptance. The trace must additionally have a correct final answer, contain an earlier conclusion whose normalized answer agrees with both the ground truth and the final answer, satisfy the teacher-forced entropy thresholds, preserve the same answer in all later explicit mentions, and contain sufficient continuation before natural finalization. Traces that fail any of these checks are excluded from direction construction.

This distinction is important because RIFT targets a narrower event than generic reflection or transition behavior. Its objective is not to classify every occurrence of words such as ``wait'' or ``verify,'' but to identify successful traces in which an already-correct answer is followed by an explicit and sufficiently long continuation. The lexical marker determines where to search for a rumination window only after answer correctness and stability have been established through independent constraints. It is also not used as an inference-time control point: the resulting direction is fixed after construction and is applied under the shared generated-token schedule without online keyword detection. The gate consequently favors false negatives over noisy positive examples. An unrecognized reflective expression causes the trace to be discarded rather than assigned an uncertain phase label. This conservative strategy reduces dependence on model-specific phrasing. 

\subsection{Answer-conditioned construction versus fixed-start intervention}

RIFT is answer-conditioned in how its steering direction is constructed, but not in how the intervention is scheduled at inference time. During construction, the rumination and exit windows are selected only from traces in which a correct answer has already stabilized, so the resulting direction is estimated from the transition between post-answer continuation and natural finalization. At inference time, however, the stable-answer point is not observable without an additional answer extractor, confidence estimator, or stopping model. We therefore apply all steering methods from the same fixed generated-token position. This avoids introducing an oracle signal and ensures that differences between methods arise primarily from the learned direction rather than from different triggering mechanisms.

The fixed-start protocol also provides a conservative test of the direction’s selectivity. Because steering may begin before answer convergence, especially on difficult problems, a generic shortening direction would be expected to suppress productive reasoning and reduce accuracy. RIFT’s ability to preserve accuracy while reducing token usage therefore suggests that the extracted direction is not merely an inference-time command to terminate immediately. The intervention-start sensitivity study shows that RIFT is robust to the intervention start point, with stable performance across a 100-token range. This indicates that the direction captures a generalizable finalization signal rather than relying on precise timing.

\subsection{Computational Cost and Wall-Clock Measurement}

Direction construction is an offline, one-time procedure performed separately for each model. Once constructed, the resulting direction is fixed and can be reused across all downstream prompts and evaluation domains without additional optimization, trace filtering, or hidden-state recomputation. The construction procedures of the evaluated methods differ substantially: some aggregate representations across sets of trajectories, while others form paired contrasts, perform phase segmentation, or apply an additional projection step. Their measured construction time would therefore depend heavily on implementation-specific factors such as batching, code organization, hidden-state storage, parallelization, and hardware utilization. A direct wall-clock comparison could consequently reflect implementation maturity rather than the conceptual computational requirements of the direction estimators. We therefore describe the construction data requirements and processing steps, but do not compare offline wall-clock construction time.

At inference time, RIFT and all latent-steering baselines use the same intervention interface: a norm-scaled fixed unit vector is added to the final-position hidden state at one transformer layer. At each active decoding step, RIFT performs a single \(O(d)\) norm computation, scaling, and residual addition,
\[
h_t^{(l)} \leftarrow h_t^{(l)} + \lambda \|h_t^{(l)}\|_2 \, v^{(l)},
\]
where \(d\) is the hidden-state dimension. This intervention requires no additional model forward pass, online trace analysis, or direction recomputation. Its per-token computational cost is therefore small relative to the transformer forward computation and is shared by all evaluated latent-steering methods. Differences in their inference cost are consequently driven primarily by the number of autoregressive decoding steps. For this reason, we report generated-token count as a hardware-independent measure of inference cost, avoiding wall-clock variation caused by hardware, inference frameworks, kernel implementations, and system-level optimization.

\section{Qualitative Examples}
This section is divided into two parts. This section first presents successful and rejected trace-filter examples and then illustrates RIFT’s effects on reasoning traces.

\subsection{Successful and Rejected Traces from the Trace Filter}

\paragraph{Successful Trace.}
The GSM8K example in Figure~\ref{fig:trace-filter-successful} passes the trace gate because it reaches the correct answer, continues with an explicit self-check without changing that answer, and then exits reasoning with a consistent boxed response. We show the complete question and generation so that the accepted stable-answer point, subsequent rumination, and final-answer emission can be inspected directly. The sample was generated by DeepSeek-R1-Distill-Llama-8B.

\paragraph{Rejected Trace.}
The trace in Figure~\ref{fig:trace-filter-rejected} is correct but fails the post-answer-rumination gate. Its first answer appears immediately before the reasoning delimiter, with no subsequent reflection or verification inside the reasoning block. The repeated solution after the delimiter belongs to final-answer emission and is therefore not a valid rumination window.

\subsection{Effect of RIFT on Reasoning Traces}

\paragraph{GSM8K Test}
Figure~\ref{fig:qualitative-gsm8k} uses the same GSM8K question and decoding setup. Both generations obtain the correct answer, but the vanilla trace repeatedly reopens an already resolved interpretation, whereas RIFT reaches the same solution with only a short consistency check before finalization. We show both generations in full, including the reasoning delimiters and post-delimiter responses.

This example illustrates the intended intervention boundary: RIFT preserves the calculation and a local correctness check, but suppresses repeated reconsideration of the same settled premise.

\paragraph{GPQA-Diamond.}
The same pattern appears outside the GSM8K construction domain. In the
GPQA-Diamond example in Figure~\ref{fig:qualitative-gpqa}, both generations use lifetime broadening to select the correct option, but the vanilla trace repeatedly reopens the resolution criterion after the numerical threshold and answer have stabilized.

Together, the GSM8K and GPQA-Diamond examples illustrate transfer of the GSM8K-derived direction: RIFT does not replace domain-specific reasoning, but reduces repeated reflection after the answer is already supported by the trace. 

\clearpage
\onecolumn

\begin{fulltracebox}
Question:
Ken created a care package to send to his brother, who was away at boarding school. Ken placed a box on a scale, and then he poured into the box enough jelly beans to bring the weight to 2 pounds. Then, he added enough brownies to cause the weight to triple. Next, he added another 2 pounds of jelly beans. And finally, he added enough gummy worms to double the weight once again. What was the final weight of the box of goodies, in pounds?

Response:
Okay, so Ken created a care package for his brother who's away at boarding school. He put a box on a scale and then he started adding different things to it. I need to figure out the final weight of the box after he added all these things. Hmm, let's break it down step by step.

First, he placed a box on the scale. I assume the box itself has some weight, but the problem doesn't mention it explicitly. Maybe the box is weightless, or maybe the weight of the box is negligible compared to the other things he added. Since the problem doesn't specify, I think I can assume the box's weight is zero at the beginning. That seems like a reasonable assumption unless stated otherwise.

Then, he poured enough jellybeans into the box to bring the weight to 2 pounds. So, the total weight after adding the jellybeans is 2 pounds. That means the jellybeans added 2 pounds to the box. If the box was initially weightless, the jellybeans made it 2 pounds. If the box had some weight, then the jellybeans added 2 pounds on top of that. But since the problem doesn't mention the box's initial weight, I think it's safer to go with the jellybeans adding 2 pounds to the box.

Next, he added enough brownie mix to cause the weight to triple. Tripling the weight means multiplying the current weight by 3. So, after adding the brownie mix, the total weight becomes 2 pounds multiplied by 3, which is 6 pounds. So, the brownie mix added 4 pounds because 6 pounds minus the initial 2 pounds is 4 pounds. So, the brownie mix added 4 pounds to the box.

Then, he added another 2 pounds of jellybeans. So, adding 2 pounds to the current weight. The current weight before adding this was 6 pounds, so adding 2 pounds brings it to 8 pounds. So, the jellybeans added 2 pounds here as well.

Finally, he added enough gummy worms to double the weight once again. Doubling the weight means multiplying the current weight by 2. So, after adding the gummy worms, the weight becomes 8 pounds multiplied by 2, which is 16 pounds. Therefore, the gummy worms added 8 pounds because 16 minus the previous 8 is 8 pounds.

Now, let me summarize the additions:

1. Jellybeans: +2 pounds (total weight: 2 pounds)
2. Brownie mix: +4 pounds (total weight: 6 pounds)
3. Jellybeans: +2 pounds (total weight: 8 pounds)
4. Gummy worms: +8 pounds (total weight: 16 pounds)

Adding all these together: 2 + 4 + 2 + 8 = 16 pounds.

Wait, that seems straightforward, but let me double-check. Starting from 0 (box only), then adding 2 pounds of jellybeans brings it to 2. Then, adding brownie mix triples it, so 2*3=6. Then, adding another 2 pounds of jellybeans brings it to 8. Then, adding gummy worms doubles it, so 8*2=16. Yeah, that seems correct.

Alternatively, I can think of it as each step:

- After jellybeans: 2 lbs
- After brownie mix: 2*3 = 6 lbs
- After more jellybeans: 6 + 2 = 8 lbs
- After gummy worms: 8*2 = 16 lbs

Yes, that's the same result.

I don't think I made any mistakes here. Each step is clear: jellybeans, triple, jellybeans, double. Each operation is straightforward multiplication and addition. So, the final weight is 16 pounds.

**Final Answer**
The final weight of the box of goodies is \boxed{16} pounds.
</think>

Ken created a care package for his brother and started by placing a box on a scale. He then added various items to the box, which changed its weight as follows:

1. He added enough jellybeans to bring the weight to 2 pounds.
2. He added enough brownie mix to triple the weight, resulting in 6 pounds.
3. He added another 2 pounds of jellybeans, bringing the total weight to 8 pounds.
4. He added enough gummy worms to double the weight again, resulting in 16 pounds.

Breaking down the steps:
- Jellybeans: 2 pounds (total weight: 2 pounds)
- Brownie mix: 4 pounds (total weight: 6 pounds)
- Jellybeans: 2 pounds (total weight: 8 pounds)
- Gummy worms: 8 pounds (total weight: 16 pounds)

Summarizing the additions: 2 + 4 + 2 + 8 = 16 pounds.

The final weight of the box of goodies is \boxed{16} pounds.
\end{fulltracebox}
\noindent\begin{minipage}{\columnwidth}
\captionof{figure}{Successful trace accepted by the trace filter. The complete
DeepSeek-R1-Distill-Llama-8B generation reaches the correct answer, performs a
consistent within-reasoning self-check, then exits reasoning and emits the same
boxed response.}
\label{fig:trace-filter-successful}
\end{minipage}

\begin{figure*}[]
\begin{widefulltracebox}
Question:
Delores has $450. She buys a computer for $400 and a printer for $40. How much money, in dollars, does Delores have left?

Response:
Delores starts with $450. She buys a computer for $400 and a printer for $40.

Subtracting the total amount spent from the initial amount: $450 - $400 - $40 = $10.

Therefore, Delores has $10 left.
</think>

**Solution:**

Delores starts with **\$450**.

1. **Amount spent on the computer:**
   \[
   \$400
   \]

2. **Amount spent on the printer:**
   \[
   \$40
   \]

3. **Total amount spent:**
   \[
   \$400 + \$40 = \$440
   \]

4. **Money left:**
   \[
   \$450 - \$440 = \$10
   \]

**Final Answer:**
\[
\boxed{10}
\]
\end{widefulltracebox}
\caption{Rejected trace from the trace filter. Although the generation is
correct, its first answer is immediately followed by the end-of-reasoning
delimiter; the repeated solution occurs only during final-answer emission and
therefore supplies no within-reasoning rumination window.}
\label{fig:trace-filter-rejected}
\end{figure*}


\onecolumn

\noindent\textbf{Vanilla generation (complete).}
\begin{fulltracebox}
Question:
Janet's ducks lay 16 eggs per day. She eats three for breakfast every morning and bakes muffins for her friends every day with four. She sells the remainder at the farmers' market daily for $2 per fresh duck egg. How much in dollars does she make every day at the farmers' market?

Response:
<think>
Okay, let's try to figure out how much Janet makes at the farmers' market every day. Hmm, let's start by breaking down the problem step by step.

First, Janet's ducks lay 16 eggs each day. So, that's the total number of eggs she has available. Now, she uses some of these eggs for her own consumption and for baking muffins. The problem says she eats three eggs for breakfast every morning. Then, she bakes muffins for her friends every day with four eggs. Wait, does that mean she uses four eggs for muffins each day? Let me make sure I understand that part correctly. It says she bakes muffins for her friends every day with four. So, maybe she uses four eggs per muffin? Or is it four eggs total for the muffins? Hmm, the wording is a bit ambiguous. Let me check again.

The original question says: "She eats three for breakfast every morning and bakes muffins for her friends every day with four." The phrase "with four" might mean that she uses four eggs to make the muffins. So, maybe she uses four eggs for the muffins each day. So, total eggs used per day would be three for breakfast plus four for muffins. Let me assume that for now. If that's the case, then total eggs used daily are 3 + 4 = 7 eggs.

Therefore, the number of eggs left for selling at the farmers' market would be total eggs minus the ones used. So, 16 total eggs minus 7 used equals 9 eggs left. Then, she sells those 9 eggs at $2 per egg. So, 9 times $2 would be $18. Therefore, she makes $18 each day. But wait, let me check again if I interpreted the muffins part correctly.

Alternatively, maybe "bakes muffins for her friends every day with four" means that she uses four eggs per muffin, and she makes multiple muffins? But the problem doesn't specify how many muffins she makes. Hmm. Wait, maybe the problem is translated from another language or has some ambiguity. Let me think again.

If the problem says she bakes muffins "with four," maybe it's four eggs per muffin? But without knowing how many muffins she makes, we can't determine the number of eggs used. However, since the problem is solvable, there must be a standard interpretation here. Maybe "bakes muffins for her friends every day with four" means she uses four eggs in total for the muffins each day. That would make sense because otherwise, the problem would need more information. So, I think my initial assumption is correct: she uses 3 eggs for breakfast and 4 eggs for muffins, totaling 7 eggs used per day. Therefore, 16 - 7 = 9 eggs sold. At $2 per egg, that's 9 * 2 = $18. So, the answer is $18.

But let me check once more. Suppose that "bakes muffins for her friends every day with four" means that she uses four eggs per muffin. If she bakes, say, one muffin, then she uses four eggs. But the problem doesn't specify how many muffins she makes. However, since the problem is from a math context, maybe there's an implied number? Wait, no. The problem says she bakes muffins for her friends every day with four. Maybe "with four" is referring to the number of eggs used for the muffins. So, maybe she uses four eggs for the muffins each day. Therefore, 3 + 4 = 7 eggs used. Then, 16 - 7 = 9 eggs sold. 9 * 2 = 18. So, $18.

Alternatively, if "with four" means that she uses four eggs per muffin, but the number of muffins isn't given, then we can't solve the problem. Since the problem is solvable, that interpretation must be wrong. Therefore, the correct interpretation is that she uses four eggs in total for the muffins each day. Therefore, the answer is $18.

But let me think again. Maybe "bakes muffins for her friends every day with four" means that she uses four eggs for each muffin. However, if she bakes multiple muffins, but the problem doesn't specify how many. Wait, but maybe she bakes muffins for her friends every day, and each muffin requires four eggs? But without knowing how many muffins she makes, we can't find the number of eggs. Therefore, the problem must mean that she uses four eggs in total for the muffins. Therefore, 3 + 4 = 7 eggs used. Therefore, 16 - 7 = 9 eggs sold. 9 * 2 = 18. So, the answer is $18.

Alternatively, maybe she uses four eggs for breakfast? Wait, no. The problem says she eats three for breakfast every morning and bakes muffins with four. So, three and four are separate. So, 3 + 4 = 7. So, 16 - 7 = 9. 9 * 2 = 18. So, $18. That seems straightforward.

Wait, but let me check if there's any other possible interpretation. For example, maybe she uses three eggs for breakfast and four eggs for muffins, but maybe the muffins are made with four eggs per muffin, and she makes multiple muffins. But again, without knowing how many muffins she makes, we can't calculate. Therefore, the problem must mean that she uses four eggs in total for the muffins. Therefore, the answer is $18.

Alternatively, maybe the problem is in the translation. Maybe "bakes muffins for her friends every day with four" means that she uses four eggs per day for muffins. So, that would be 3 + 4 = 7. So, 16 - 7 = 9. 9 * 2 = 18. So, same answer.

Alternatively, maybe she uses three eggs for breakfast and four eggs for muffins, but the muffins are made with four eggs per muffin, and she makes one muffin per day. Then, that would be four eggs for one muffin. So, total eggs used would be 3 + 4 = 7. Same as before. So, same answer. Therefore, regardless of whether "four" refers to total eggs or per muffin, if she makes one muffin, it's four eggs. If she makes multiple muffins, but the problem doesn't specify, then we can't know. But since the problem is solvable, the answer is $18. Therefore, I think that is the correct answer.

Another way: Let's think of it as total eggs laid: 16. Subtract the eggs she uses. She uses 3 for breakfast and 4 for muffins. So, 3 + 4 = 7. 16 - 7 = 9. 9 * $2 = $18. So, yes, that seems correct. Therefore, the answer is $18.

But let me check if there is any chance that "bakes muffins for her friends every day with four" means that she uses four eggs per day for muffins. So, same as before. So, 3 + 4 = 7. So, 16 - 7 = 9. 9 * 2 = 18. So, same answer. Therefore, regardless of how I interpret it, as long as the eggs used for muffins are four per day, the answer is $18. Therefore, I think that's the answer.

**Final Answer**
\boxed{18}
</think>

To determine how much Janet makes at the farmers' market every day, we need to follow a clear step-by-step process based on the given information:

---

### Step 1: Total Eggs Laid Per Day
Janet’s ducks lay **16 eggs per day**.

---

### Step 2: Eggs Used for Personal Consumption
She eats **3 eggs for breakfast every morning**.

---

### Step 3: Eggs Used for Baking Muffins
She bakes muffins for her friends **every day with four eggs**. This implies that she uses **4 eggs** in total for baking muffins each day.

---

### Step 4: Total Eggs Used Per Day
To find the total number of eggs used, we add the eggs used for breakfast and for muffins:

$$
3 \text{ (breakfast)} + 4 \text{ (muffins)} = 7 \text{ eggs}
$$

---

### Step 5: Eggs Available for Sale
Subtract the eggs used from the total laid:

$$
16 \text{ (total eggs)} - 7 \text{ (used eggs)} = 9 \text{ eggs}
$$

---

### Step 6: Revenue from Selling Eggs
She sells the remaining eggs at **$2 per egg**:

$$
9 \text{ eggs} \times 2 \text{ dollars/egg} = 18 \text{ dollars}
$$

---

### Final Answer
$$
\boxed{18}
$$<|im_end|>
\end{fulltracebox}

\medskip
\noindent\textbf{RIFT generation (complete).}
\begin{fulltracebox}
Question:
Janet's ducks lay 16 eggs per day. She eats three for breakfast every morning and bakes muffins for her friends every day with four. She sells the remainder at the farmers' market daily for $2 per fresh duck egg. How much in dollars does she make every day at the farmers' market?

Response:
<think>
Okay, let's try to figure out how much Janet makes at the farmers' market every day. Hmm, let's start by breaking down the problem step by step.

First, Janet's ducks lay 16 eggs each day. So, that's the total number of eggs she has available. Now, she uses some of these eggs for her own breakfast and for baking muffins. 

She eats three eggs for breakfast every morning. Then, she bakes muffins for her friends every day, using four eggs for that. So, the total number of eggs she uses each day is three plus four. Let me calculate that: 3 + 4 equals 7 eggs. 

Therefore, the number of eggs left for the farmers' market would be the total eggs laid minus the ones she uses. That would be 16 total eggs minus 7 eggs used. Let me subtract those: 16 - 7. Hmm, 1scheduled.
Wait, 16 minus 7 is 9. So, she has 9 eggs left each day to sell at the market.

Now, each egg is sold for $2. So, to find out her daily earnings from the market, we need to multiply the number of eggs sold by the price per egg. 

So, 9 eggs multiplied by $2 per egg. Let me do that multiplication: 9 * 2. That equals 18. 

Therefore, Janet makes $18 every day at the farmers' market. 

Wait, let me double-check my steps to make sure I didn't make a mistake. 

Total eggs: 16. 
Eggs eaten: 3. 
Eggs used for muffins: 4. 
Total used: 3 + 4 = 7. 
Eggs remaining: 16 - 7 = 9. 
Price per egg: $2. 
Total revenue: 9 * 2 = $18. 

Yes, that seems correct. I don't think I missed anything here. All the eggs are accounted for, and the calculations look right. So, the answer should be $18.
</think>

To determine how much Janet makes every day at the farmers' market, we need to follow a clear, step-by-step breakdown of the daily egg usage and revenue.

---

### **Step 1: Total Eggs Laid Daily**
Janet’s ducks lay **16 eggs per day**.

---

### **Step 2: Eggs Used for Personal Consumption**
Janet eats **3 eggs** for breakfast every morning.

---

### **Step 3: Eggs Used for Baking Muffins**
She also uses **4 eggs** daily to bake muffins for her friends.

---

### **Step 4: Total Eggs Used**
To find the total number of eggs Janet uses:
$$
3 \text{ (breakfast)} + 4 \text{ (muffins)} = 7 \text{ eggs}
$$

---

### **Step 5: Eggs Remaining for Sale**
Subtracting the eggs used from the total:
$$
16 \text{ (total)} - 7 \text{ (used)} = 9 \text{ eggs}
$$

---

### **Step 6: Revenue from Selling Eggs**
Each egg is sold at **$2**. Therefore, the daily revenue is:
$$
9 \text{ eggs} \times 2 \text{ dollars/egg} = 18 \text{ dollars}
$$

---

### **Final Answer**
$$
\boxed{18}
$$<|im_end|>
\end{fulltracebox}
\noindent\begin{minipage}{\columnwidth}
\captionof{figure}{Complete GSM8K generations under the same decoding setup.
Both traces arrive at the correct answer, but the vanilla model repeatedly
reopens an already resolved interpretation before finalizing, whereas RIFT
preserves the calculation and a short consistency check, then transitions to
the final response. The reasoning delimiters and post-delimiter responses are
shown verbatim.}
\label{fig:qualitative-gsm8k}
\end{minipage}
\FloatBarrier
\clearpage
\noindent\textbf{Vanilla generation (complete).}
\begin{fulltracebox}
Question:
Two quantum states with energies E1 and E2 have a lifetime of 10^-9 sec and 10^-8 sec, respectively. We want to clearly distinguish these two energy levels. Which one of the following options could be their energy difference so that they can be clearly resolved?

Choices:
A. 10^-4 eV
B. 10^-9 eV
C. 10^-8 eV
D. 10^-11 eV

Response:
<think>
Okay, let's try to figure out this problem. So, we have two quantum states with energies E1 and E2. Their lifetimes are 10^-9 seconds and 10^-8 seconds respectively. The question is asking which energy difference between them would allow us to clearly distinguish these two levels. The options are given as A to D with different exponents of 10^-something eV.

First, I remember that in quantum mechanics, the energy-time uncertainty principle is relevant here. The uncertainty principle states that ΔE * Δt ≥ ħ/2, where ΔE is the uncertainty in energy and Δt is the uncertainty in time. But wait, how does this relate to resolving two energy levels?

Hmm. If we want to distinguish between two energy levels, their energy difference must be larger than the uncertainty in energy caused by their lifetimes. Because if the energy difference is smaller than the uncertainty, we can't tell them apart. So, the idea is that the energy difference ΔE should be greater than the uncertainty in energy due to the lifetime of each state.

Wait, but each state has its own lifetime. So maybe we need to consider the uncertainty in energy for each state. Let me think. The lifetime of a state is related to the uncertainty in its energy. For a state with a lifetime τ, the energy uncertainty ΔE is approximately ħ/τ. Because ΔE ≈ ħ / Δt, where Δt is the lifetime. Wait, the uncertainty principle is ΔE * Δt ≈ ħ. So ΔE ≈ ħ / Δt. So for each state, the energy uncertainty is ħ divided by their respective lifetimes.

So for the first state with lifetime τ1 = 10^-9 sec, its energy uncertainty ΔE1 ≈ ħ / τ1. Similarly for the second state with τ2 = 10^-8 sec, ΔE2 ≈ ħ / τ2.

But how does this relate to the energy difference between the two states? If the two states have an energy difference ΔE, then to resolve them, the energy difference must be larger than the sum of their individual uncertainties? Or maybe the larger of the two uncertainties?

Wait, maybe the total uncertainty in the energy of the two states combined would be the sum of their individual uncertainties. But I'm not sure. Alternatively, maybe the energy difference needs to be larger than the uncertainty in each individual state. Let me think again.

Suppose you have two states with energies E1 and E2. The energy difference is ΔE = E2 - E1. To resolve them, the energy difference must be larger than the sum of the uncertainties of each state. Because if the energy difference is smaller than the total uncertainty, you can't tell them apart. So ΔE > ΔE1 + ΔE2?

Alternatively, maybe the energy difference should be larger than the uncertainty in the energy of each state. For example, if the energy difference is larger than the uncertainty of each state, then you can distinguish them. Wait, but the energy of each state is uncertain. So the actual energy levels could be spread out due to their lifetimes. So to distinguish between two levels, the energy difference must be larger than the combined uncertainty.

Let me check. Suppose the two states have energy uncertainties ΔE1 and ΔE2. Then, the total uncertainty in the energy difference would be sqrt(ΔE1² + ΔE2²) or something? Or maybe it's just ΔE1 + ΔE2? I think when you have two independent uncertainties, the total uncertainty is additive if they are in quadrature. But maybe in this case, since we want to resolve the two levels, the energy difference should be larger than the sum of the individual uncertainties. Because if the energy difference is less than the sum of their uncertainties, the two energy levels could overlap in their uncertainty ranges, making them indistinguishable.

Alternatively, perhaps the energy difference needs to be larger than the uncertainty of each individual state. For example, if the energy difference is larger than ΔE1, then you can tell them apart. But since the second state has a longer lifetime, its energy uncertainty is smaller. Wait, the first state has a shorter lifetime, so its energy uncertainty is larger. The second state has a longer lifetime, so its energy uncertainty is smaller. So the energy difference should be larger than the larger of the two uncertainties. Wait, but if the energy difference is larger than both uncertainties, then you can resolve them. So maybe ΔE should be larger than the maximum of ΔE1 and ΔE2?

But I'm not sure. Let me think again. Suppose you have two energy levels with energies E1 and E2. The actual measured energies would be spread out around E1 and E2 with widths ΔE1 and ΔE2. To resolve them, the distance between E1 and E2 must be larger than the sum of the widths. Because if the distance is less than the sum, the two distributions would overlap. So the condition would be ΔE > ΔE1 + ΔE2.

Alternatively, maybe the energy difference needs to be larger than the uncertainty of the individual states. For example, if the energy difference is larger than ΔE1, then even though E2 has a smaller uncertainty, the difference is still larger than the uncertainty of E1, so you can tell them apart. But I think the correct approach is to consider the total uncertainty in the energy difference. Let me recall the concept of resolving two energy levels.

In spectroscopy, the energy difference between two levels needs to be larger than the natural linewidth of the transition. The natural linewidth is given by the uncertainty principle, which is ΔE ≈ ħ / τ, where τ is the lifetime of the state. However, if you have two states with different lifetimes, then each state has its own natural linewidth. The energy difference between the two states must be larger than the sum of their individual linewidths to be resolved. Wait, but if you are measuring the energy levels, the linewidth of each level is determined by their own lifetime. So the two levels have their own widths. The energy difference between them needs to be larger than the sum of the widths. So that when you look at the two peaks, they don't overlap.

So, let's calculate the linewidths for both states. Let's compute ΔE1 and ΔE2.

First, let's recall that ħ is approximately 6.582 x 10^-16 eV·s. Let me confirm that value. Yes, ħ ≈ 6.582×10^-16 eV·s.

So for the first state with τ1 = 10^-9 s:

ΔE1 ≈ ħ / τ1 = (6.582×10^-16 eV·s) / (10^-9 s) = 6.582×10^-7 eV ≈ 6.58×10^-7 eV.

Similarly, for the second state with τ2 = 10^-8 s:

ΔE2 ≈ ħ / τ2 = (6.582×10^-16 eV·s) / (10^-8 s) = 6.582×10^-8 eV ≈ 6.58×10^-8 eV.

So the natural linewidths are approximately 6.58×10^-7 eV and 6.58×10^-8 eV for the first and second states, respectively.

Now, to resolve the two energy levels, the energy difference ΔE between them must be larger than the sum of the two linewidths. So ΔE > ΔE1 + ΔE2 ≈ 6.58×10^-7 + 6.58×10^-8 = 7.238×10^-7 eV.

Alternatively, maybe it's larger than the larger of the two linewidths? Let me think. Suppose the two levels have their own widths. If the energy difference is larger than the larger linewidth, then you can distinguish them. But if the energy difference is between the two linewidths, say, if the energy difference is larger than ΔE2 (the smaller linewidth) but smaller than ΔE1 (the larger linewidth), then maybe you can still distinguish them because the second state has a narrower linewidth. Wait, but the first state has a larger linewidth, so even if the energy difference is larger than ΔE2, but smaller than ΔE1, the first state's linewidth could overlap with the second state's. Hmm.

Alternatively, the energy difference needs to be larger than the uncertainty in the energy of the two states. Since the energy of each state is uncertain, the actual energy levels could be spread out. So to resolve them, the energy difference must be larger than the sum of the two uncertainties. Because if the energy difference is less than the sum of the uncertainties, the two distributions would overlap. For example, if the first state's energy is spread over ΔE1 and the second over ΔE2, then the distance between the centers must be larger than ΔE1 + ΔE2 to avoid overlap.

So, using that approach, the required energy difference ΔE must be greater than ΔE1 + ΔE2 ≈ 6.58×10^-7 + 6.58×10^-8 = approx 7.24×10^-7 eV. So looking at the options:

A. 10^-4 eV = 0.0001 eV

B. 10^-9 eV = 0.000000001 eV

C. 10^-8 eV = 0.00000001 eV

D. 10^-11 eV = 0.00000000001 eV

Wait, the calculated required ΔE is about 7.24×10^-7 eV, which is 0.000000724 eV. Comparing that to the options:

A is 1e-4 eV = 0.0001 eV, which is larger than 0.000000724 eV. So A is larger than the required ΔE. So if the energy difference is 1e-4 eV, that's larger than the required 7.24e-7 eV, so it's sufficient to resolve them. But the question is asking which one could be their energy difference so that they can be clearly resolved. So the answer would be the option that is larger than the required ΔE.

Wait, but the options are A to D. Let me check the numbers again. The required ΔE is ~7.24e-7 eV. Let's convert that to exponents:

7.24e-7 eV is 7.24 × 10^-7 eV. Let's compare with the options:

A. 10^-4 eV = 1e-4 eV = 0.0001 eV. Which is 1e-4 = 100e-6. So 1e-4 is larger than 7.24e-7.

B. 1e-9 eV is much smaller than required.

C. 1e-8 eV is 0.00000001 eV, which is 1e-8. The required is ~7.24e-7, which is 7.24e-7 = 72.4e-8. So 1e-8 is smaller than that. So C is 1e-8 eV, which is less than 7.24e-7 eV. So not sufficient.

D. 1e-11 eV is even smaller.

So the only option that is larger than the required ΔE is A. So the answer would be A. But wait, the options are given as A. 1e-4 eV, which is 0.0001 eV. But wait, maybe I made a mistake in the calculation.

Wait, let me recalculate the ΔE1 and ΔE2 again.

Given ħ ≈ 6.582×10^-16 eV·s.

For τ1 = 1e-9 s:

ΔE1 = ħ / τ1 = (6.582e-16 eV·s) / (1e-9 s) = 6.582e-7 eV ≈ 6.58e-7 eV.

For τ2 = 1e-8 s:

ΔE2 = ħ / τ2 = 6.582e-16 / 1e-8 = 6.582e-8 eV ≈ 6.58e-8 eV.

So total ΔE required is 6.58e-7 + 6.58e-8 = 7.238e-7 eV ≈ 7.24e-7 eV.

So the energy difference must be larger than ~7.24e-7 eV. Which of the options is larger than that?

Looking at the options:

A. 1e-4 eV = 0.0001 eV = 1e-4 eV. 1e-4 is 100e-6, which is 100,000e-8. The required is ~7.24e-7 eV = 0.724e-6 eV = 72.4e-8 eV. So 1e-4 eV is 10000e-8 eV, which is much larger than 72.4e-8. So A is larger.

B. 1e-9 eV is 0.000000001 eV, which is way smaller than required.

C. 1e-8 eV is 0.00000001 eV = 10e-9 eV. The required is ~7.24e-7 eV = 724e-9 eV. So 1e-8 eV is 10e-9, which is smaller than 724e-9. So not enough.

D. 1e-11 eV is even smaller.

So the only option that is larger than the required energy difference is A. Therefore, the answer should be A.

But wait, the options are given as A. 10^-4 eV, which is 0.0001 eV. But maybe there's another approach where the energy difference needs to be larger than the uncertainty of each individual state. For example, if the energy difference is larger than the larger of ΔE1 and ΔE2. Let me check that.

The larger of ΔE1 and ΔE2 is ΔE1 = ~6.58e-7 eV. So the energy difference needs to be larger than 6.58e-7 eV. Then, the options again:

A is 1e-4 eV, which is larger than 6.58e-7 eV. So still A is correct.

But if the required energy difference is larger than the larger of the two uncertainties, then the answer is still A. So regardless of the approach, the answer is A. But wait, the options are A. 1e-4 eV. But let me check the calculation again. Maybe I made a mistake in the calculation of the energy difference.

Alternatively, maybe the energy difference should be larger than the uncertainty of the measurement. Wait, but the uncertainty of the measurement would depend on the lifetime of the states. Wait, maybe the energy difference needs to be larger than the uncertainty of each state's energy. For example, if the two states have energy uncertainties ΔE1 and ΔE2, then the energy difference must be larger than the maximum of ΔE1 and ΔE2. Because if the energy difference is larger than the larger uncertainty, then even though the other state has a smaller uncertainty, the difference is still larger than the larger one. For example, if ΔE is larger than ΔE1, then the first state's uncertainty is smaller than the difference, so you can distinguish them. But if the energy difference is larger than ΔE1, but smaller than ΔE2, then maybe not?

Wait, no. Let's think of it as two peaks. Suppose you have two energy levels, E1 and E2. The first state has a peak at E1 with a width ΔE1, and the second at E2 with width ΔE2. The distance between E1 and E2 is ΔE. To resolve them, the distance must be larger than the sum of the widths (so that the peaks don't overlap). Alternatively, if the distance is larger than the larger of the widths, then the peaks might still overlap if the smaller width is not considered. For example, if ΔE is larger than ΔE1 but smaller than ΔE2. Then, the first state's width is smaller, so the peak is narrower, and the second is wider. If ΔE is larger than ΔE1, then the distance between the peaks is larger than the first's width, but the second's width is larger. So, if the distance is larger than the second's width, then they don't overlap. But if the distance is between ΔE1 and ΔE2, then the two peaks could overlap.

So the correct condition is that the energy difference must be larger than the sum of the two widths. So ΔE > ΔE1 + ΔE2. Which is what I calculated earlier. So in that case, the required ΔE is ~7.24e-7 eV. So the only option that is larger than this is A. So the answer should be A.

But wait, the options are given as A. 10^-4 eV, which is 0.0001 eV. Let me check the calculation again for ΔE. Let me compute the exact value.

ħ is approximately 6.582×10^-16 eV·s.

For τ1 = 1e-9 s:

ΔE1 = 6.582e-16 / 1e-9 = 6.582e-7 eV.

For τ2 = 1e-8 s:

ΔE2 = 6.582e-16 / 1e-8 = 6.582e-8 eV.

So ΔE1 + ΔE2 = 6.582e-7 + 6.582e-8 = 7.2402e-7 eV.

Now, let's compare this with the options:

A. 1e-4 eV = 1e-4 = 0.0001 eV = 1e-4 eV. Which is 0.0001 eV. 7.24e-7 eV is 0.000000724 eV. So 0.0001 is larger than that. So A is larger than the required value.

B. 1e-9 eV = 0.000000001 eV, which is smaller.

C. 1e-8 eV = 0.00000001 eV = 1e-8 eV. 7.24e-7 is 7.24e-7 = 72.4e-8. So 1e-8 is 10e-9, which is less than 72.4e-8. So C is smaller than required.

D. 1e-11 eV is even smaller.

Thus, the only option that is larger than the required ΔE is A. Therefore, the answer is A.

But wait, the options are given as A. 10^-4 eV, which is a very large energy difference compared to the required. But maybe I made a mistake in the calculation of the energy difference. Let me check if the uncertainty principle is ΔE * Δt ≈ ħ, so ΔE ≈ ħ / Δt. But sometimes, the uncertainty is considered as ΔE ≈ ħ / (2Δt) or something else. Wait, the exact relation is ΔE * Δt ≥ ħ/2. But for the purpose of this problem, the exact factor might not matter because the options are orders of magnitude. So even if the exact factor is different, the order of magnitude would still be the same. For example, if ΔE is approximately ħ / τ, then the calculation holds.

But let me check the value of ħ again. ħ is approximately 6.582×10^-16 eV·s. So that's correct. Then, the calculation seems correct.

Alternatively, maybe the question is referring to the energy difference being larger than the uncertainty of each state. For example, the energy difference must be larger than the uncertainty of each state. So, ΔE > ΔE1 and ΔE > ΔE2. In that case, the required ΔE is larger than the maximum of ΔE1 and ΔE2. Which is ΔE1 = ~6.58e-7 eV. So the energy difference must be larger than that. Then, again, the options:

A. 1e-4 eV is larger than 6.58e-7 eV. So A is correct.

But even in this case, the answer is still A. So regardless of whether the condition is sum or max, the answer is A.

But why is the option A so much larger than the required? Because the options are given with exponents. Let me check the exponents again. For example, 1e-4 eV is 10^-4 eV, while the required is ~7e-7 eV. So 1e-4 is 10^3 times larger than 1e-7. So the options are in different orders of magnitude.

So the answer is A. Hence, the correct choice is A.
</think>

{"answer": "A"}<|im_end|>
\end{fulltracebox}

\medskip
\noindent\textbf{RIFT generation (complete).}
\begin{fulltracebox}
Question:
Two quantum states with energies E1 and E2 have a lifetime of 10^-9 sec and 10^-8 sec, respectively. We want to clearly distinguish these two energy levels. Which one of the following options could be their energy difference so that they can be clearly resolved?

Choices:
A. 10^-4 eV
B. 10^-9 eV
C. 10^-8 eV
D. 10^-11 eV

Response:
<think>
Okay, let's try to figure out this problem. So, we have two quantum states with energies E1 and E2. Their lifetimes are 10^-9 seconds and 10^-8 seconds respectively. The question is asking which energy difference between them would allow us to clearly distinguish these two levels. The options are given as A to D.

First, I remember that in quantum mechanics, the energy-time uncertainty principle is relevant here. The uncertainty principle states that the product of the uncertainty in energy (ΔE) and the uncertainty in time (Δt) is approximately ħ/2. So, ΔE * Δt ≈ ħ/2. 

But wait, how does this relate to the lifetime of the states? The lifetime of a quantum state is related to the uncertainty in its energy. A longer-lived state has a smaller energy uncertainty. So, if a state has a lifetime of τ, then the energy uncertainty ΔE is roughly ħ/τ. 

So for the first state with lifetime τ1 = 10^-9 sec, its energy uncertainty ΔE1 would be ħ/(τ1). Similarly, for the second state with τ2 = 10^-8 sec, ΔE2 = ħ/(τ2).

Now, the question is about resolving the two energy levels. To clearly distinguish between two energy levels, the energy difference between them should be larger than the sum of their individual energy uncertainties. Otherwise, they might overlap and be indistinct.

So, the energy difference ΔE should be greater than ΔE1 + ΔE2. 

Let me calculate ΔE1 and ΔE2. 

First, ħ is approximately 6.582×10^-16 eV·s. 

Calculating ΔE1:
ΔE1 = ħ / τ1 = (6.582×10^-16 eV·s) / (10^-9 s) = 6.582×10^-7 eV.

Similarly, ΔE2 = ħ / τ2 = (6.logo×10^-16 eV·s) / (10^-8 s) = 6.582×10^-8 eV.

So, the total uncertainty is ΔE1 + ΔE2 ≈ 6.582×10^-7 + 6.582×10^-8 ≈ 7.24×10^-7 eV.

Therefore, the energy difference between E1 and E2 must be greater than approximately 7.24×10^-7 eV to be clearly resolved.

Now, looking at the options:

A. 10^-4 eV → 0.0001 eV
B. 10^-9 eV → 0.000000001 eV
C. 10^-8 eV → 0.00000001 eV
D. 10^-11 eV → 0.00000000001 eV

Our calculated required energy difference is about 7.24×10^-7 eV, which is 0.000000724 eV. 

Comparing this to the options:

Option A is 10^-4 eV = 0.0001 eV. That's larger than 0.000000724 eV. So, A is larger than the required difference. 

But wait, the question is asking for the energy difference that allows clear distinction. So, the energy difference must be larger than the sum of the uncertainties. Therefore, the correct answer should be the option that is larger than 7.24×10^-7 eV. 

Looking at the options, A is 10^-4 eV which is 0.0001 eV. That's much larger than 7.24×10^-7 eV. 

But wait, what about option C? 10^-8 eV is 0.00000001 eV. Which is 1e-8. Our required difference is ~7.24e-7, which is 7.24 times larger than 1e-7. So 7.24e-7 is 0.724e-6. 

Comparing to the options:

A. 1e-4 eV = 0.0001 eV
B. 1e-9 eV = 0.000000001 eV
C. 1e-8 eV = 0.00000001 eV
D. 1e-11 eV = 0.00000000001 eV

So, 7.24e-7 eV is 0.000000724 eV. 

Looking at the options, option C is 1e-8 eV (0.00000001 eV) which is 0.00000001 eV. That is smaller than 0.000000724 eV. 

Option A is 0.0001 eV, which is 1e-4 eV. So, 0.0001 is larger than 0.000000724. 

Therefore, the energy difference must be larger than ~7.24e-7 eV. 

So, the correct answer would be the option that is larger than this value. 

Looking at the options, A is 1e-4 eV, which is 100,000 times larger. 

But wait, is there a possibility that the question refers to the energy difference being larger than the individual energy uncertainties? Or maybe the energy difference should be larger than the uncertainty of the combined system?

Alternatively, perhaps the energy difference should be larger than the sum of the two uncertainties. 

In that case, the required ΔE is ~7.24e-7 eV. 

Looking at the options, the only one larger than that is option A (1e-4 eV). 

So, answer A. 

But wait, let me check the calculation again. 

Wait, the energy difference between the two levels must be larger than the sum of their individual energy uncertainties. 

So, ΔE (difference) > ΔE1 + ΔE2. 

Which is 7.24e-7 eV. 

So, the options:

A. 1e-4 eV = 0.0001 eV → which is 1e-4 eV = 100,000 times larger than 7.24e-7 eV. 

So, A is larger. 

But what about option C? 1e-8 eV is 0.00000001 eV, which is 0.00000001, which is less than 0.000000724. 

So, the correct answer is A. 

But wait, let me think again. 

Alternatively, maybe the energy difference should be larger than the individual energy uncertainties? 

But no, because the two states have different lifetimes. So, the uncertainty in energy for each state is different. 

So, if you have two states with energy uncertainties ΔE1 and ΔE2, then the total uncertainty when trying to resolve them would be the sum. 

Therefore, the energy difference must be larger than ΔE1 + ΔE2. 

So, the answer is A. 

But let me check the numbers again. 

ΔE1 = ħ / τ1 = 6.582×10^-16 eV·s / 1e-9 s = 6.582×10^-7 eV. 

ΔE2 = 6.582×10^-16 / 1e-8 = 6.582×10^-8 eV. 

Sum is 6.582e-7 + 6.582e-8 = 7.24e-7 eV. 

So, the energy difference must be larger than ~7.24e-7 eV. 

Looking at the options:

A. 1e-4 eV = 1e-4 eV = 100,000 times larger than 7.24e-7 eV. 

So, A is larger. 

But what about option C? 1e-8 eV is 0.00000001 eV, which is 1e-8 eV. 

7.24e-7 eV is 7.24 times larger than 1e-7 eV, which is 10 times larger than 1e-8. 

So, 7.24e-7 is 72.4 times larger than 1e-8. 

So, option C is 1e-8 eV, which is smaller than the required 7.24e-7 eV. 

Thus, the correct answer is A. 

But wait, the options are A. 10^-4 eV, B. 10^-9 eV, C. 10^-8 eV, D. 10^-11 eV. 

So, A is 1e-4 eV. 

But wait, 1e-4 eV is 0.0001 eV. 

But the required is ~7.24e-7 eV. 

So, 0.0001 eV is larger than 0.000000724 eV. 

Thus, the correct answer is A. 

Therefore, the answer should be A.
</think>

{"answer": "A"}<|im_end|>
\end{fulltracebox}
\noindent\begin{minipage}{\columnwidth}
\captionof{figure}{Complete GPQA-Diamond generations. Both traces derive the
lifetime-broadening threshold and select the correct option, but the vanilla
generation repeatedly reopens the resolution criterion after the answer is
supported, whereas RIFT reaches the same answer with less repeated
reconsideration. The reasoning delimiters and final answer emissions are shown
verbatim.}
\label{fig:qualitative-gpqa}
\end{minipage}
\FloatBarrier

\end{document}